\documentclass[10pt,twocolumn,letterpaper]{article}

\usepackage[pagenumbers]{cvpr} 

\newcommand{\OurMethod}{{CoMem}}

\definecolor{cvprblue}{rgb}{0.21,0.49,0.74}
\usepackage[pagebackref,breaklinks,colorlinks,allcolors=cvprblue]{hyperref}

\usepackage{booktabs,amssymb}
\usepackage{xcolor,colortbl}
\definecolor{ablationblue}{RGB}{234,244,250}
\usepackage{tabularx}

\usepackage{algorithm}
\usepackage{algpseudocode}
\definecolor{algblue}{RGB}{40,85,135}
\definecolor{algbg}{RGB}{230,239,248}
\newcommand{\algheading}[1]{%
    \begingroup
    \setlength{\fboxsep}{2pt}%
    \colorbox{algbg}{\strut\textbf{#1}}%
    \endgroup
}

\def\confName{CVPR}
\def\confYear{2027}

\title{Learning from Competing Memories for Egocentric 3D Object Tracking}

\author{Zhipeng Du\textsuperscript{1} \hspace{0.8em}  Jan Eric Lenssen\textsuperscript{2,3}  \hspace{0.8em}  Hakan Bilen\textsuperscript{1}\\[8pt]
 \normalsize\textsuperscript{1}University of Edinburgh \quad \normalsize\textsuperscript{2}Max Planck Institute for Informatics, SIC \quad\normalsize\textsuperscript{3}Saarland University, SIC\\
}

\begin{document}
\twocolumn[{%
    \renewcommand\twocolumn[1][]{#1}%
    \maketitle
    
\vspace{-22px}
\begin{minipage}{\textwidth}
    \centering
    \includegraphics[width=\linewidth]{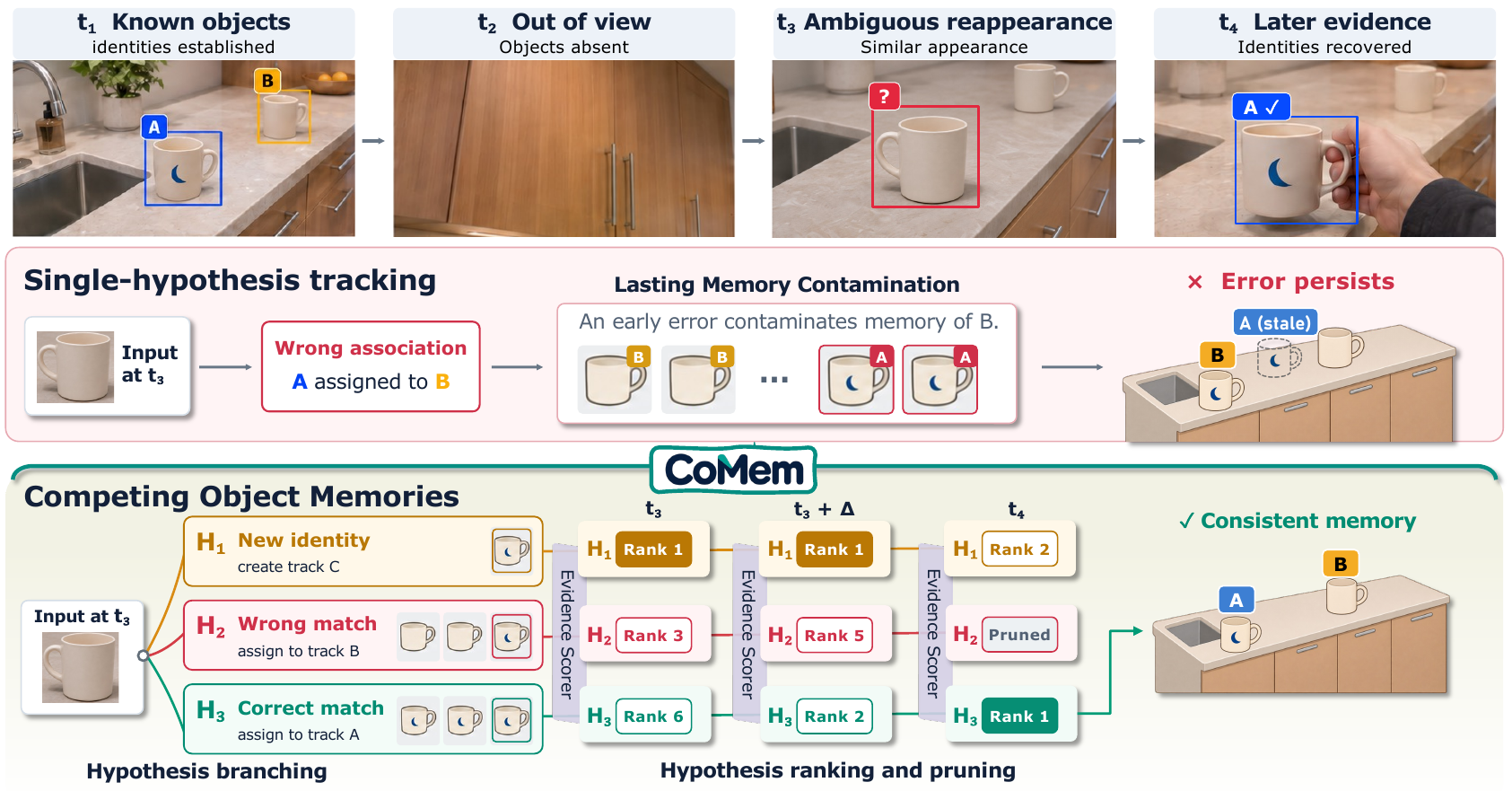}
    \vspace{-15px}
    \captionof{figure}{\textbf{Resolving ambiguous associations with competing object memories.} When an object reappears ambiguously, previous egocentric tracker maintaining a single association history can commit to an incorrect match, contaminating its object memory and propagating the error. \textbf{CoMem} retains multiple hypotheses with competing association histories, and ranks them using evidence stored in their memories as new observations arrive. As illustrated by the top-row frames and the green branch at the bottom, an initially lower-ranked correct hypothesis becomes the preferred interpretation, resolving the earlier association ambiguity. {For clarity,  we show only the track memories involved in the ambiguous association.}
    }
    \label{fig:teaser}
\end{minipage}
    \vspace{1em}
}]

\begin{abstract}
    Persistent egocentric 3D object tracking requires maintaining object identities and locations despite prolonged observation gaps and changes in appearance and position. Existing methods commit to a single association hypothesis, allowing incorrect assignments to propagate through track memories. We propose \emph{CoMem}, which maintains multiple competing association histories with independently evolving object memories. CoMem trains an association model across alternative memory states, exposing it to errors from previous tracking decisions. It further learns to rank competing hypotheses by comparing historical association evidence both within and across alternative memories. Together, these components improve tracking robustness by preserving plausible interpretations until further observations help resolve ambiguity. Experiments on EPIC-KITCHENS, IT3DEgo, and HD-EPIC demonstrate state-of-the-art performance across all three datasets.
\end{abstract}

\section{Introduction}
\label{sec:intro}

Humans perceive the 3D world from an egocentric perspective, observing only a fraction of their surroundings at any moment. Yet, as objects enter and leave view, we maintain a persistent representation of the world that supports reasoning and interaction beyond immediate visual observations. This allows us to recognize previously encountered objects and reason about their locations even when they are no longer visible.

Inspired by this capability, Out of Sight, Not Out of Mind (OSNOM)~\cite{plizzari2025osnom} formulates the task of tracking active objects in 3D from egocentric videos, maintaining their identities and locations even during occlusion or absence from the camera's field of view. Compared with conventional multi-object tracking, persistent egocentric tracking involves rapid camera motion, prolonged gaps between observations, and changes in object appearance and location~\cite{dunnhofer2025tracking}. These factors make data association particularly ambiguous, as the same observation may plausibly correspond to multiple previously encountered objects.

Existing approaches~\cite{plizzari2025osnom,chalk2026whareformer} address this task by associating incoming observations with stored object tracks. Lift, Match and Keep (LMK)~\cite{plizzari2025osnom} uses appearance and spatial cues for association, while Whareformer~\cite{chalk2026whareformer} learns to combine these cues through a transformer. 
However, both commit to a single set of assignments at each frame and update their track memories accordingly. When observations are ambiguous, an incorrect association can introduce erroneous evidence into a track's memory, influencing subsequent assignments and propagating identity errors over time. Moreover, committing to a single interpretation discards plausible alternatives that could be resolved by later observations. As illustrated in \cref{fig:teaser}, an object may reappear ambiguously after leaving view, while later observations reveal evidence that distinguishes competing identity interpretations. Such ambiguity is particularly problematic in long-term egocentric tracking, where discriminative evidence may only become available after substantial periods of occlusion or absence.

Multiple-hypothesis tracking (MHT)~\cite{reid1979mht} addresses premature commitment by maintaining competing association histories. Subsequent methods incorporate online appearance models~\cite{kim2015iccv} and learned trajectory scoring~\cite{kim2018eccv}, while training on model-generated errors has also been explored to improve robustness~\cite{maksai2019eliminating,ross2011dagger}. These methods evaluate candidate trajectories using accumulated appearance, motion, and association evidence to identify plausible tracking histories. 
However, a seemingly strong association may still be ambiguous when alternative tracks provide comparable evidence. Moreover, the same observation may be supported differently across hypotheses because earlier assignments have shaped their object memories. Comparing evidence within and across hypotheses could therefore help assess association reliability and identify more accurate tracking histories.

In this work, we propose \OurMethod{} (Competing Object Memories), a framework for persistent egocentric 3D object tracking that learns from competing association histories and their independently evolving object memories. Our approach introduces two complementary learning components. 
First, \textit{Learning from Competing Histories} trains a shared association model across multiple competing memory states, exposing it to different interpretations of the same observations, including histories affected by earlier tracking errors.
Second, \textit{Multi-level Evidence Comparison for Hypothesis Ranking} learns to evaluate competing histories by comparing historical association evidence. It assesses the support for assigned and alternative tracks within each hypothesis and compares different interpretations of the same observations across hypotheses, before aggregating this evidence to predict global hypothesis quality.
These components enable \OurMethod{} to learn reliable associations under imperfect memories and retain plausible interpretations as further observations help resolve ambiguity.
{CoMem consistently outperforms the previous state of the art across three benchmarks, with mPCL improvements of 17.2 and 5.1 points on IT3DEgo and HD-EPIC, respectively.}

Our contributions are threefold:
\begin{itemize}
    \item We introduce CoMem, a multi-hypothesis framework for persistent egocentric 3D object tracking that maintains independently evolving object memories to support association learning and hypothesis selection.
    \item We propose learning from competing histories, a training strategy that supervises a shared association model across alternative memory states, exposing it to ambiguous and erroneous tracking histories.
    \item We develop a multi-level evidence-based hypothesis scorer that compares historical association evidence within and across competing hypotheses to learn their relative tracking quality.
\end{itemize}

\section{Related Work}
\label{sec:relatedwork}

\noindent\textbf{Egocentric Tracking.} Egocentric tracking has been studied through deformation-aware tracking~\cite{huang2023tracking}, cross-view person association~\cite{ardeshir2018integrating,han2021multiple}, episodic object memories~\cite{goletto2024amego,manigrasso2026wacv,tang2023neurips}, language-guided 3D grounding~\cite{achlioptas2020referit3d,chen2020scanrefer,arnaud2025locate3d} and visual query localization~\cite{mai2023egoloc,khosla2025relocate}. These approaches primarily address image-space tracking, cross-view associations, or episodic object interactions, rather than continuously estimating the 3D locations of objects outside the camera's view. 
Recent egocentric 3D trackers exploit scene geometry to associate observations~ \cite{alletto2015egocentric,
bhalgat20243d,hao2024ego3dt,zhao2024it3dego,banerjee2025hot3d}. 
OSNOM~\cite{plizzari2025osnom} introduces persistent 3D tracking of active objects both in and out of view, with LMK combining appearance and spatial cues through Hungarian
matching~\cite{munkres1957algorithms}. Whareformer~\cite{chalk2026whareformer} extends this setting with a learned association transformer and online appearance memory. Our work builds on this memory-based formulation and introduces multi-hypothesis tracking, focusing on association learning and hypothesis selection across competing object memories.

\noindent\textbf{Multi-Hypothesis Tracking.}
Classical MHT~\cite{reid1979mht} maintains alternative
data-association histories, while subsequent methods
incorporate hypothesis-specific appearance
models~\cite{kim2015iccv}, learned trajectory
scoring~\cite{kim2018eccv}, efficient iterative
hypothesis selection~\cite{sheng2018iterative}, and training strategies
that reduce exposure bias~\cite{maksai2019eliminating}.
Multiple hypotheses have also been explored in related
tasks~\cite{paul2025make,ding2025sam2long,chen2026hypothesis}, including video instance segmentation~\cite{ding2025sam2long,xu2019mhp,ravi2025sam2}, 3D pose estimation~\cite{holmquist2023diffpose}, and language-model reasoning~
\cite{evans2026entropyinformed}. 
Unlike methods that score tracking histories independently, CoMem learns associations across competing global memory states and ranks hypotheses by comparing historical evidence for selected assignments and their alternatives, both within and across hypotheses.
\section{Method}
\label{sec:method}

\begin{figure*}
    \centering
    \includegraphics[width=\linewidth]{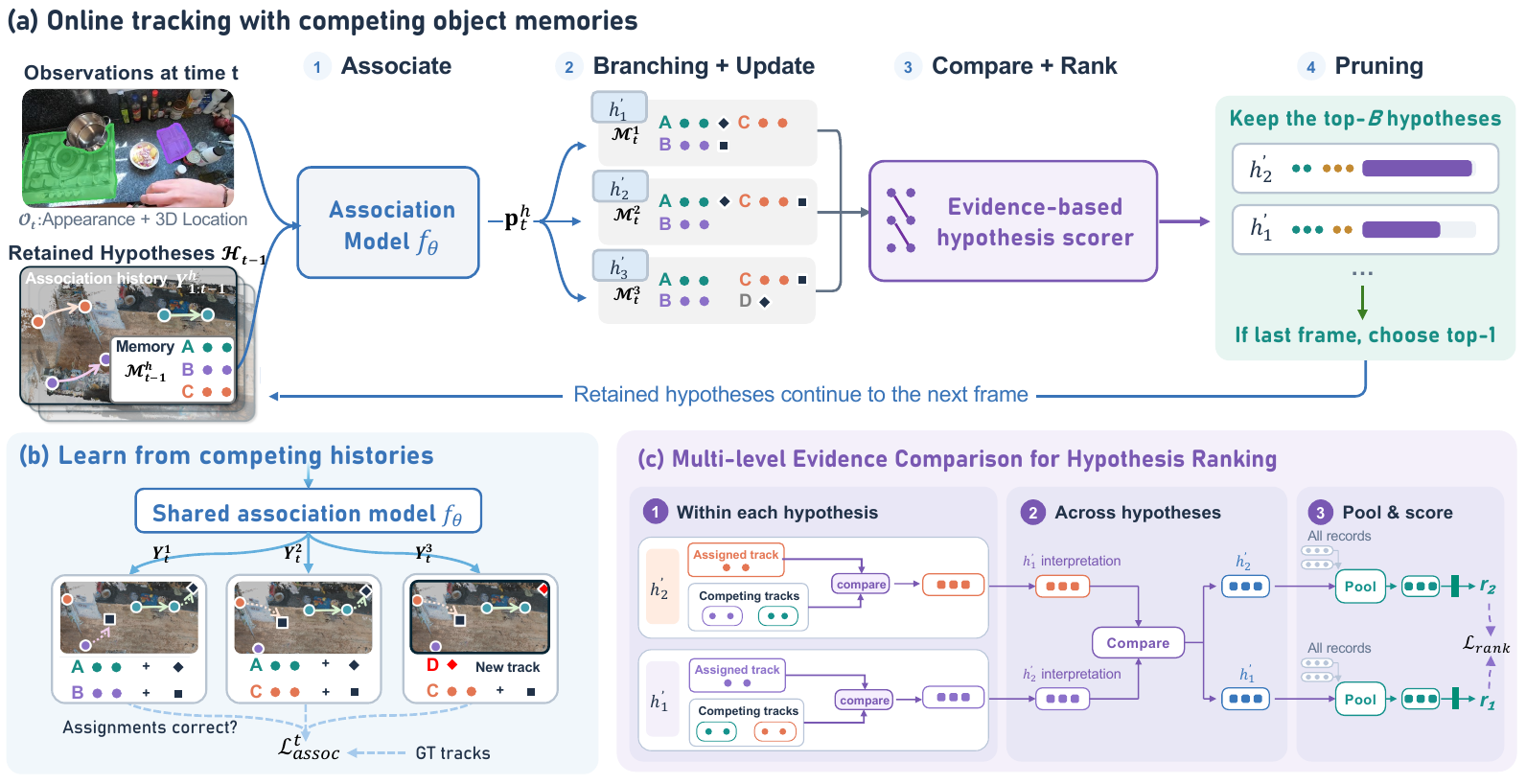}
    \vspace{-10px}
    \caption{\textbf{Overview of CoMem}. (a) At each frame, a shared association model generates candidate assignments, which branch into hypotheses with independently updated object memories. An evidence-based scorer ranks the candidates, retaining the top-$B$ for the next frame and selecting the top-ranked hypothesis at the final frame. (b) We train the association model across competing memory histories using hypothesis-specific supervision through $\mathcal{L}_{\mathrm{assoc}}$, exposing it to memories affected by previous tracking errors. (c) We compare evidence for assigned and competing tracks within each hypothesis, then compare interpretations of the same observation across hypotheses. The resulting evidence tokens are pooled across records to score each hypothesis, with supervision from $\mathcal{L}_{\mathrm{rank}}$.
    }
    \vspace{-10px}\label{fig:overview}
\end{figure*}

Our method builds on Whareformer~\cite{chalk2026whareformer}, extending its memory-based association model from a single memory state to multiple competing histories. \cref{fig:overview} illustrates CoMem. We first review the tracking formulation, then describe competing object memories, association learning, and hypothesis ranking.

\subsection{Preliminaries}
\label{sec:preliminaries}

\noindent\textbf{Persistent Egocentric 3D Object Tracking.}
Given an egocentric video of $T$ frames, let $\mathcal{O}_t=\{o_t^n\}_{n=1}^{N_t}$ denote the set of object observations at time $t$, where each observation $o_t^n=(\mathbf{a}_t^n,\mathbf{x}_t^n)$ comprises an appearance descriptor $\mathbf{a}_t^n\in\mathbb{R}^{D}$ and an estimated 3D location $\mathbf{x}_t^n\in\mathbb{R}^{3}$ in a shared world coordinate system. The OSNOM task~\cite{plizzari2025osnom} requires associating these observations with persistent object identities and maintaining their estimated 3D locations, including when objects are occluded or outside the camera's field of view. Following the OSNOM setting, we assume object masks are provided rather than predicted by the tracker. Tracking proceeds online, using only observations up to the current time $t$.

\noindent\textbf{Memory-based Object Association.}
Whareformer~\cite{chalk2026whareformer} represents the scene through a collection of object memories: 
\begin{equation} 
    \mathcal{M}_t=\{\mathcal{T}_t^k\}_{k=1}^{K_t}, \qquad \mathcal{T}_t^k=(\mathcal{A}_t^k,\mathcal{X}_t^k), \label{eq:object_memory} 
\end{equation} where $K_t$ is the number of tracked objects, $\mathcal{A}_t^k$ stores long-term appearance representations, and $\mathcal{X}_t^k$ stores recent 3D locations. 
The appearance memory is maintained using DenStream~\cite{cao2006denstream}, which incrementally clusters appearance descriptors into persistent and transient micro-clusters with representative centroids and temporally decayed weights.

For each observation $o_t^n$ and existing track $k$,
Whareformer computes appearance and spatial distances:
\begin{equation}
    d_{t,nk}^{\mathrm{app}}
    =\min_{\mathbf{a}\in\mathcal{A}_{t-1}^k}
    \|\mathbf{a}_t^n-\mathbf{a}\|_2^2,\quad
    d_{t,nk}^{\mathrm{loc}}
    =\min_{\mathbf{x}\in\mathcal{X}_{t-1}^k}
    \|\mathbf{x}_t^n-\mathbf{x}\|_2.
    \label{eq:memory_distances}
\end{equation}
These distances are embedded into association tokens and processed by a transformer together with a learnable new-track token~\cite{chalk2026whareformer,price2022unweavenet}. The resulting model $f_\theta$, parameterized by $\theta$, predicts an association distribution
\begin{equation}
    \mathbf{p}_t^n
    =f_\theta(o_t^n,\mathcal{M}_{t-1}).
    \label{eq:memory_association}
\end{equation}
$[\mathbf{p}_t^n]_j$ denotes the probability of assigning the observation to option $j$ where $j=0$ indicates the creation of a new track, and $j\in\{1,\ldots,K_{t-1}\}$ indexes existing tracks.

\noindent\textbf{Memory Updates.}
Given the predicted association distributions, Whareformer resolves a joint assignment $Y_t=\{y_t^n\}_{n=1}^{N_t}$, assigning each observation to an existing track or a new identity while preventing multiple observations from matching the same existing track. The resulting memories are updated through
\begin{equation}
    \mathcal{M}_t =\mathcal{U}(\mathcal{M}_{t-1},\mathcal{O}_t,Y_t),
    \label{eq:memory_update}
\end{equation}
where $\mathcal{U}$ is a non-learnable update procedure that uses DenStream clustering to maintain appearance representations and a fixed-length buffer of recent 3D locations, or initializes a new memory for an unmatched observation. During training, Whareformer uses teacher forcing to construct memories from ground-truth assignments, whereas inference updates a single memory state using greedy search over predicted associations.

\subsection{Tracking with Competing Object Memories}
\label{sec:multi_hypothesis}

Rather than committing to a single association history, \OurMethod{} maintains multiple hypotheses with independently evolving object memories. At each frame, the shared association model predicts assignments conditioned on each hypothesis's memory. Alternative assignments generate child hypotheses with updated memories, after which the top candidates are retained for subsequent tracking. This framework provides competing memory states for association learning and hypothesis ranking.

\noindent\textbf{Global tracking hypotheses.}
At time $t$, we maintain a set of hypotheses $\mathcal{H}_t$, where each hypothesis $h$ consists of an association history $Y_{1:t}^h$, its resulting memory state $\mathcal{M}_t^h$, and a cumulative association score $s_t^h$:
\begin{equation}
    h_t=(Y_{1:t}^h,\mathcal{M}_t^h,s_t^h).
    \label{eq:tracking_hypothesis}
\end{equation}
Each hypothesis maintains a coherent collection of memories, allowing updates to one track to influence its competition with other tracks during subsequent associations.

\noindent\textbf{Hypothesis branching and updates.}
For each retained hypothesis $h\in\mathcal{H}_{t-1}$, the shared association model $f_\theta$ predicts association probabilities $\mathbf{p}_t^{n,h}$ for each observation $o_t^n$, conditioned on the hypothesis-specific memory $\mathcal{M}_{t-1}^h$. We generate up to $C$ highest-probability feasible joint assignments $Y_t$ per hypothesis, where each observation is assigned to exactly one existing or new track, no existing track receives multiple observations, and multiple new tracks may be initialized.

Each joint assignment $Y_t=\{y_t^n\}_{n=1}^{N_t}$ extends the parent hypothesis $h$ to a child hypothesis $h'$, whose memory and cumulative association score are updated as follows:
\begin{equation}
    \begin{aligned}
        \mathcal{M}_t^{h'}
        &=\mathcal{U}(\mathcal{M}_{t-1}^h,\mathcal{O}_t,Y_t),\\
        s_t^{h'}
        &=s_{t-1}^h+
        \sum_{n=1}^{N_t}
        \log[\mathbf{p}_t^{n,h}]_{y_t^n}.
    \end{aligned}
    \label{eq:hypothesis_update}
\end{equation}
Each child independently updates a copy of its parent's memory using $\mathcal U$, allowing different assignments to produce distinct memory states.

\noindent\textbf{Hypothesis pruning.}
To control the exponential growth of the hypothesis tree, we maintain a bounded beam of at most $B$ hypotheses. Branching produces a candidate set $\mathcal{H}_t^c$ with $|\mathcal{H}_t^c|\leq CB$, from which the top $B$ hypotheses are retained. During association training, candidates are selected according to their cumulative association scores $s_t^h$. Since these scores may favour incorrect histories reinforced by earlier errors, we introduce a learned hypothesis scorer in \cref{sec:hypothesis_ranking} to evaluate their historical association evidence.

\subsection{Learning from Competing Histories}
\label{sec:association_learning}

Association predictions depend on object memories shaped by earlier tracking decisions. Consequently, incorrect associations can corrupt these memories and lead to further errors, while alternative association histories may provide more reliable interpretations of the same observations. To account for this uncertainty, we train a shared association model across competing histories with independently evolving memories, enabling it to learn from diverse memory states, including those affected by earlier association errors.

\noindent\textbf{Hypothesis-specific supervision.}
For each retained hypothesis $h\in\mathcal{H}_{t-1}$, we supervise the association predictions $\mathbf{p}_t^{n,h}$ using targets defined with respect to its track identities. During training, each track is associated with the ground-truth identity of the observation that initialized it. For an observation $o_t^n$, the target $y_t^{n,h}$ is the earliest initialized track corresponding to its ground-truth identity, or the new-track label if no such track exists. This correspondence remains fixed despite subsequent incorrect associations or track fragmentation, enabling the model to learn associations from memories affected by earlier tracking errors.

\noindent\textbf{Association learning objective.}
We supervise the shared association model across all retained hypotheses and observations using cross-entropy:
\begin{equation}
    \mathcal{L}_{\mathrm{assoc}}^t
    =
    \frac{1}{|\mathcal{H}_{t-1}|}
    \sum_{h\in\mathcal{H}_{t-1}}
    \frac{1}{N_t}
    \sum_{n=1}^{N_t}
    \operatorname{CE}
    \left(
    \mathbf{p}_t^{n,h},
    y_t^{n,h}
    \right).
    \label{eq:association_loss}
\end{equation}
The loss supervises the shared association model $f_\theta$ across different memory contexts for the same observations.

\subsection{Multi-level Evidence Comparison for Hypothesis Ranking}
\label{sec:hypothesis_ranking}

After hypothesis branching, we must determine which candidate histories to retain. Cumulative association scores can be unreliable because incorrect assignments alter object memories, potentially reinforcing subsequent errors. 
To assess the reliability of past decisions, we retain the evidence available when each observation was assigned, including its compatibility with the selected track and plausible alternatives. 
As illustrated in \cref{fig:overview}(c), our learned scorer evaluates this historical evidence at two levels: comparing the assigned track with other candidate tracks within each hypothesis and contrasting interpretations of the same observations across hypotheses.
The resulting evidence representations are aggregated to rank the candidate histories.

\noindent\textbf{Persistent association evidence.}
Once an observation is assigned to track $k$ under hypothesis $h$, its appearance descriptor updates an existing centroid or creates a new one. We augment this centroid with the observation's 3D location and pre-update association evidence:
\begin{equation}
    \widetilde{\mathcal{A}}_t^{k,h}[c]
    =
    \left(
    \mathbf{a}_{t,c}^{k,h},
    \mathbf{x}_{t,c}^{k,h},
    e_{t,c}^{k,h}
    \right),
    \label{eq:augmented_appearance_memory}
\end{equation}
where $c$ indexes an appearance centroid, $\mathbf{a}_{t,c}^{k,h}$ denotes its appearance representation, and $\mathbf{x}_{t,c}^{k,h}$ and $e_{t,c}^{k,h}$ store the location and association evidence of the observation that most recently updated it.

Each evidence record $e$ stores the assigned observation's appearance and 3D location, its frame and detection indices, and reference appearance--location pairs retrieved from the assigned and competing tracks before the memory update. These references preserve the evidence available at the time of assignment. Subsequent centroid updates replace its stored location and evidence record, allowing the memory to retain evidence from multiple past decisions. Further details of reference selection are provided in the supplementary material.

\noindent\textbf{Local evidence encoding.}
For each evidence record $e$, a shared MLP $\Phi_{\mathrm{loc}}$ encodes appearance and 3D distances between its observation and reference centroids. Averaging these features per track produces an assigned-track token $\mathbf v_e^k$ and competing-track tokens $\{\mathbf v_e^u\}$. Details of the distance features are provided in the supplementary material.

\noindent\textbf{Within-hypothesis comparison.}
The support for an association is more informative when considered relative to plausible alternative tracks. For each evidence record $e$, we compare the assigned-track token $\mathbf v_e^k$ with competing-track tokens $\mathbf v_e^u$ using a shared MLP. Mean and max pooling aggregate these comparisons, which are fused with the assigned-track token to obtain $\widetilde{\mathbf v}_e^k$, capturing the relative support for the selected assignment.

\noindent\textbf{Cross-hypothesis comparison.}
Within-hypothesis comparisons alone cannot determine whether another tracking history provides stronger evidence for the same observation. We therefore align historical records across candidate hypotheses using their frame and detection indices, allowing comparisons even when assignments agree but their supporting memories differ. A shared MLP compares the corresponding within-hypothesis tokens, followed by mean and max pooling and feature fusion to obtain the comparison-aware token $\widehat{\mathbf v}_e^k$. Details of both comparison modules are provided in the supplementary material.

\noindent\textbf{Global hypothesis scoring.}
For each hypothesis $h$, we aggregate its comparison-aware evidence tokens across all retained appearance centroids using multi-head attention pooling with a shared learnable query $\mathbf q$. The pooled representation is combined with the centered cumulative association score to predict a scalar hypothesis score:
\begin{equation}
    r_t^h =
    \Phi_{\mathrm{sc}}
    \Bigl(
    [
    \operatorname{AttnPool}_{\mathbf{q}}
    (\{\widehat{\mathbf{v}}_{e_{t,c}^{k,h}}^k\}_{k,c});
    \operatorname{Center}(s_t^h)
    ]
    \Bigr),
    \label{eq:global_hypothesis_score}
\end{equation}
where $(k,c)$ indexes the retained appearance centroids across all tracks in hypothesis $h$,  and $\operatorname{Center}(s_t^h)$ subtracts the mean cumulative association score across the candidate hypotheses. Since the evidence tokens incorporate cross-hypothesis comparisons, each predicted score depends on the competing candidate memories. We retain the top $B$ hypotheses for subsequent tracking.

\noindent\textbf{Ranking supervision.}
We train the scorer on candidate hypotheses generated during online tracking rollouts. For each hypothesis $h$, we compute a ground-truth quality score $q_t^h$ as the average of IDF1 and mPCL, evaluated by comparing its predicted tracks with ground-truth tracks up to time $t$. We use these scores to establish pairwise rankings between candidate hypotheses. For pairs $(h,g)$ satisfying $q_t^h>q_t^g$, we minimize
\begin{equation}
    \mathcal{L}_{\mathrm{rank}}
    =
    \frac{1}{|\mathcal{P}_t|}
    \sum_{(h,g)\in\mathcal{P}_t}
    \log\left(
    1+\exp(-(r_t^h-r_t^g))
    \right),
    \label{eq:memory_ranking_loss}
\end{equation}
where $\mathcal{P}_t=\{(h,g):q_t^h>q_t^g\}$ denotes the set of valid ordered hypothesis pairs. This objective encourages hypotheses with higher ground-truth tracking quality to receive higher predicted scores. At the end of inference, the highest-scoring retained hypothesis provides the final tracking output.

\subsection{Training Procedure}
\label{sec:training}

We train the association model and hypothesis scorer in two stages. First, we initialize the association model from pretrained Whareformer~\cite{chalk2026whareformer} and optimize $\mathcal L_{\mathrm{assoc}}$. Training gradually transitions from teacher-forced memory updates to predicted multi-hypothesis rollouts, with hypotheses generated and pruned using cumulative association scores. Gradients are computed for association predictions, while discrete assignments, hypothesis selection, and memory updates are treated as non-differentiable.

In the second stage, we freeze the association model and train the evidence encoding, comparison, attention pooling, and scoring networks using $\mathcal L_{\mathrm{rank}}$. Candidate hypotheses are generated through online tracking rollouts, and the ranking loss supervises their relative quality. 

\section{Experiments}
\label{sec:experiments}


\begin{table}[t]
\centering
\small
\setlength{\tabcolsep}{3pt}
\renewcommand{\arraystretch}{1.08}

\caption{\textbf{Results on EPIC-KITCHENS, IT3DEgo, and HD-EPIC.}
CoMem achieves the best performance among non-oracle methods
in each metric column, shown in \textbf{bold}.}
\vspace{-5px}
\resizebox{\columnwidth}{!}{%
\begin{tabular}{@{}lcccccc@{}}
\toprule
& \multicolumn{2}{c}{\textbf{EPIC-KITCHENS}}
& \multicolumn{2}{c}{\textbf{IT3DEgo}}
& \multicolumn{2}{c}{\textbf{HD-EPIC}} \\
\cmidrule(lr){2-3}
\cmidrule(lr){4-5}
\cmidrule(lr){6-7}
Method & mPCL & IDF1 & mPCL & IDF1 & mPCL & IDF1 \\
\midrule

OSL~\cite{plizzari2025osnom}
& 1.2 & 36.8
& 1.1 & 21.4
& 0.7 & 41.9 \\

Random Matching
& 2.6 & 1.4
& 2.5 & 3.3
& 21.2 & 15.2 \\

OSOM~\cite{plizzari2025osnom}
& 8.3 & \textit{(100)}
& 26.5 & \textit{(100)}
& 0.7 & \textit{(100)} \\

ByteTrack~\cite{zhang2022bytetrack}
& 12.3 & 31.0
& 0.8 & 7.5
& 21.8 & 28.8 \\

{IT3DEgo~\cite{zhao2024it3dego}}
& {40.0} & {71.0}
& {27.5} & {57.1}
& {39.2} & {51.0} \\

LMK~\cite{plizzari2025osnom}
& 53.0 & 70.0
& 31.0 & 69.2
& 34.5 & 28.0 \\

LMK-Inf
& 60.9 & 76.6
& 40.8 & 75.5
& 36.5 & 31.9 \\

Whareformer~\cite{chalk2026whareformer}
& 72.2 & 84.0
& 58.1 & 87.9
& 41.6 & 51.6 \\

\midrule
\textbf{CoMem}
& \textbf{75.6} & \textbf{86.1}
& \textbf{75.3} & \textbf{91.3}
& \textbf{46.7} & \textbf{55.4} \\
\bottomrule
\end{tabular}%
}

\label{tab:comparisons}
\end{table}

\begin{figure}
    \centering
    \includegraphics[width=\linewidth]{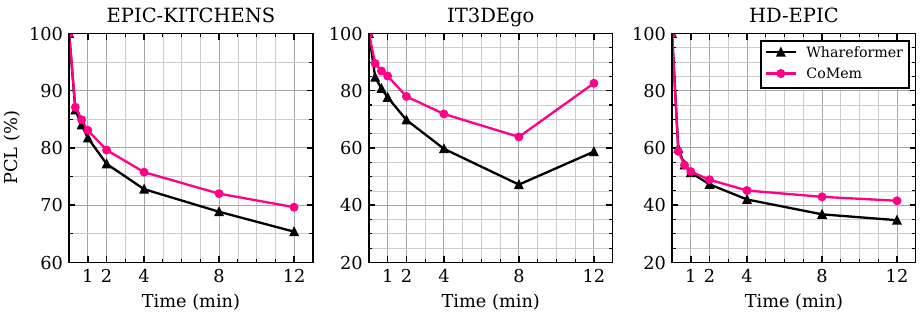}
    \vspace{-20px}
    \caption{Comparison of PCL over sequence length (time). }
    \vspace{-15px}
    \label{fig:comparison_pcl}
\end{figure}

\subsection{Experimental Setups}

\noindent\textbf{Datasets.} Following Whareformer~\cite{chalk2026whareformer}, we train CoMem on the EPIC-KITCHENS~\cite{damen2022epic} training split and evaluate it on the corresponding test split, IT3DEgo, and HD-EPIC. The OSNOM subset of EPIC-KITCHENS contains 110 sequences, split into 56 training and 54 test sequences. We follow the evaluation protocol of~\cite{plizzari2025osnom,chalk2026whareformer}, using keyframes with at least three active objects. IT3DEgo~\cite{zhao2024it3dego} contains 50 videos recorded with HoloLens2 in 10 indoor scenes, introducing changes in both environments and capture device. HD-EPIC~\cite{perrett2025hd} contains 156 egocentric kitchen videos recorded with Aria glasses~\cite{engel2023aria}, with sparse annotations at object pick-up and placement events. The model trained on EPIC-KITCHENS is applied to both datasets without additional training.

\noindent\textbf{Evaluation metrics}. We adopt the same metrics, mean Percentage of Correct Locations (mPCL) and IDF1~\cite{ristani2016performance}, as~\cite{chalk2026whareformer}. 
mPCL measures the long-term 3D object location accuracy over time, including when objects are out of sight. IDF1 measures whether object identities are correctly and consistently associated through the long egocentric videos.

\begin{figure}
    \centering
    \includegraphics[width=\linewidth]{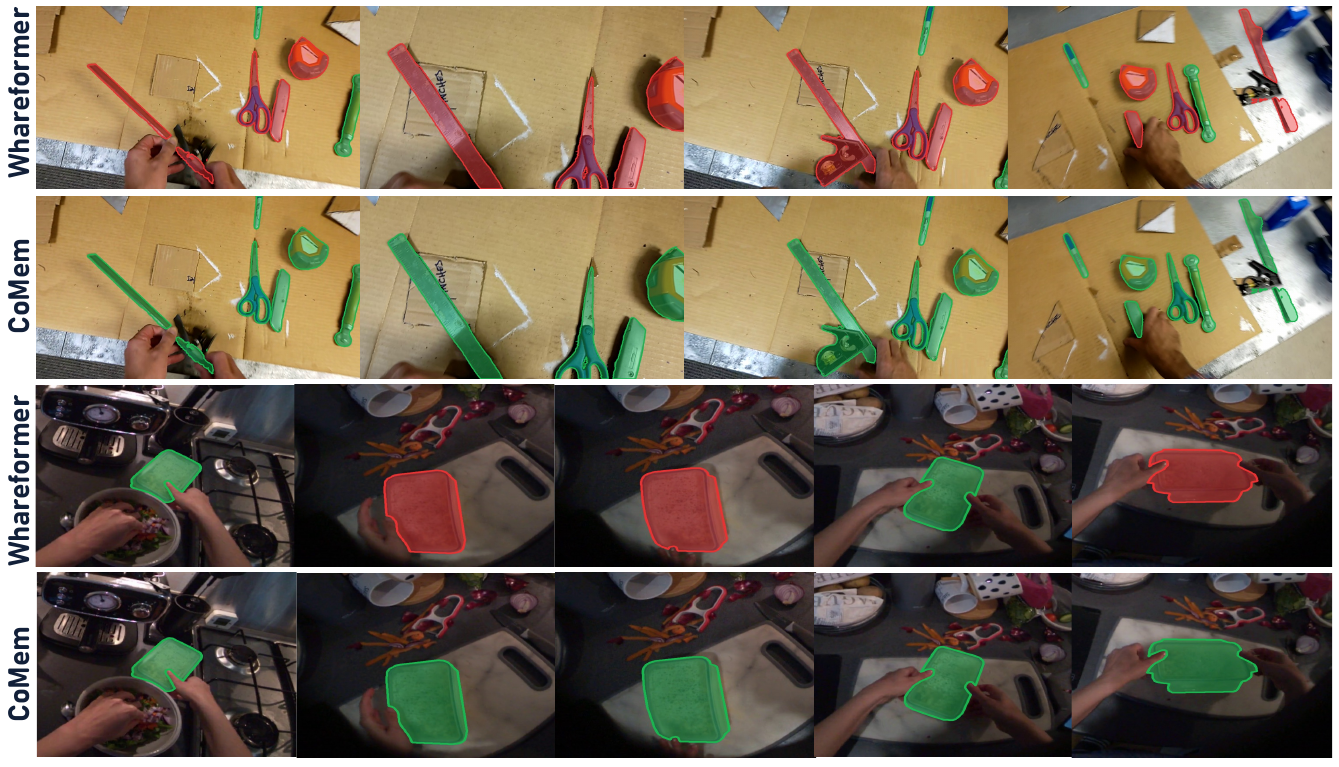}
    \vspace{-20px}
    \caption{\textbf{Qualitative results on challenging cases.} CoMem consistently outperforms Whareformer in scenes with clutter (top) and objects in close spatial proximity (bottom). Green and red masks indicate correct and incorrect associations, respectively.}
    \vspace{-15px}
    \label{fig:qualitative_2d}
\end{figure}

\noindent\textbf{Baselines.}
We compare CoMem with random matching, OSL and the OSOM oracle~\cite{plizzari2025osnom}, ByteTrack~\cite{zhang2022bytetrack}, IT3DEgo~\cite{zhao2024it3dego}, LMK~\cite{plizzari2025osnom} and its infinite-memory variant LMK-Inf, and the learning-based tracker Whareformer~\cite{chalk2026whareformer}. We report baseline results from~\cite{chalk2026whareformer} and use the same object masks and 3D locations to ensure a fair comparison. 
Detailed descriptions of the methods are provided in the supplementary material.

\noindent\textbf{Implementation details.}
We adopt the association model in \cite{chalk2026whareformer}, and train it on sequences with 64 views for 100 epochs through multi-hypothesis online learning, supervising associations under competing memory histories. We then freeze it and train the hypothesis scorer for 10 epochs. We set both the expansion rate $C$ and beam width $B$ to 3 during training and evaluation, except on IT3DEgo, where we use 3 and 9 respectively. Following~\cite{chalk2026whareformer}, we pre-extract DINOv2~\cite{oquab2023dinov2} appearance features and reduce their dimensionality using PCA. We also align depth estimates to obtain object locations in a shared 3D world coordinate system.

\begin{figure}
    \centering
    \includegraphics[width=\linewidth]{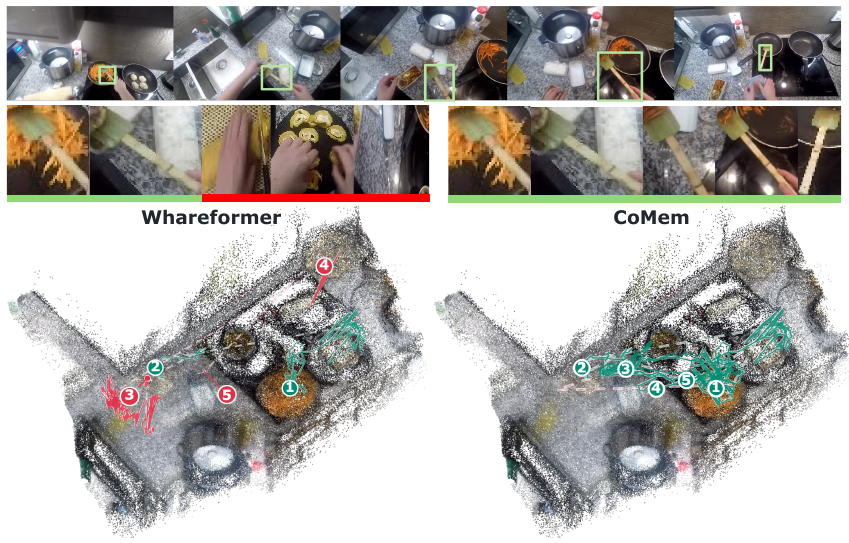}
    \caption{\textbf{Long-sequence qualitative results.}
A spatula tracked over 45,329 frames with 3,659 annotated observations.
Top: Five sampled frames with detection boxes.
Middle: Associated detection crops from Whareformer (left) and CoMem (right), with green/red bars indicating correct/incorrect associations.
Bottom: Predicted 3D trajectories.
CoMem preserves the spatula's identity in 98.7\% of observations, versus 31.5\% for Whareformer.}
    \vspace{-20px}
    \label{fig:qualitative_3d}
\end{figure}

\begin{figure*}
    \centering
    \includegraphics[width=\linewidth]{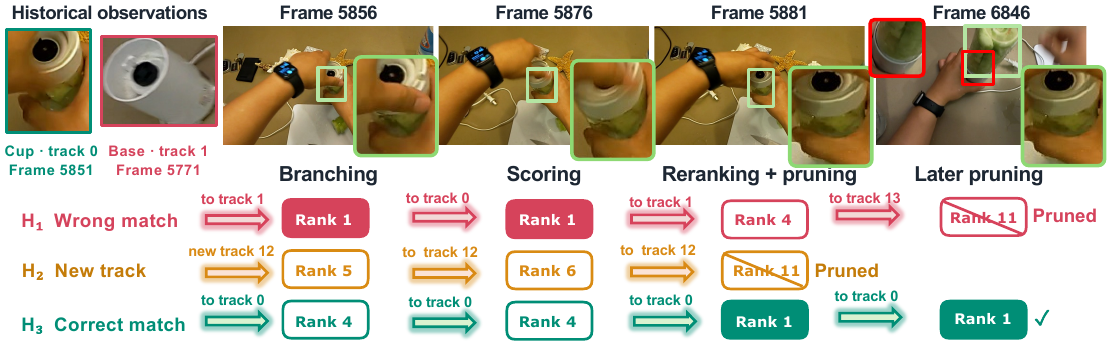}
    \vspace{-15px}
    \caption{\textbf{Multi-hypothesis inference in CoMem.}
A visually similar cup and base that belong to the same blender are initially separate and later assembled (frame 6846).
CoMem considers assigning the cup to the base's track, creating a new track, or preserving its identity.
The correct hypothesis rises from fourth to first rank, while incorrect alternatives are pruned.}
    \vspace{-5px}\label{fig:vis_mht_inf}
\end{figure*}

\begin{table*}[t]
\centering
\small
\setlength{\tabcolsep}{8pt}
\renewcommand{\arraystretch}{1.08}

\begin{minipage}[t]{0.30\textwidth}
\vspace{0pt}
\centering
\caption{Ablation study of the core components.}
\vspace{-5px}
\begin{tabular}{lcc}
\toprule
Method & mPCL & IDF1 \\
\midrule
Baseline & 58.1 & 87.9 \\
\midrule
+ MHT & 64.1 & 89.3\\
+ learning & 71.9 & 90.0\\

\textbf{+ scoring (full)} & \textbf{75.3} & \textbf{91.3} \\
\bottomrule
\end{tabular}

\label{tab:abl_core}
\end{minipage}
\hfill\hspace*{-4pt}
\begin{minipage}[t]{0.36\textwidth}
\vspace{0pt}
\centering
\caption{Analysis of different hypothesis scorer strategies. }
\vspace{-5px}
\begin{tabular}{lcc}
\toprule
Type of Scorer & mPCL & IDF1 \\
\midrule
Likelihood-correction & 72.0& 90.8 \\
State-based & 71.5& 89.4 \\
Pairwise-global & 72.0& 90.3\\
\midrule

\textbf{Evidence scorer} & \textbf{75.3} & \textbf{91.3} \\
\bottomrule
\end{tabular}

\label{tab:abl_management}
\end{minipage}
\hspace*{4pt}\hfill
\begin{minipage}[t]{0.30\textwidth}
\vspace{0pt}
\centering
\caption{Ablation of within- and cross-hypothesis comparison.}
\vspace{-5px}
\begin{tabular}{cccc}
\toprule
Within & Cross & mPCL & IDF1 \\
\midrule
$\times$ & $\times$ & 66.7& 90.3 \\
$\checkmark$ & $\times$ & 69.4& 90.8\\
$\times$ & $\checkmark$ & 71.5& 91.1\\
\midrule
$\checkmark$ & $\checkmark$ & \textbf{75.3} & \textbf{91.3} \\
\bottomrule
\end{tabular}

\label{tab:abl_comparisons}
\end{minipage}
\vspace{-16px}
\end{table*}

\subsection{Results}

We show results on all three datasets in \cref{tab:comparisons}. 
On EPIC-KITCHENS, CoMem achieves 75.6 mPCL and 86.1 IDF1, surpassing Whareformer by 3.4 and 2.1, respectively. The same model also improves cross-dataset performance without additional training. On IT3DEgo, CoMem reaches 75.3 mPCL and 91.3 IDF1, corresponding to gains of 17.2 and 3.4 points. On HD-EPIC, it achieves 46.7 mPCL and 55.4 IDF1, improving by 5.1 and 3.8 points. These results show gains in both persistent 3D localization and identity consistency across different capture devices and environments.

\noindent\textbf{Performance over sequence length.}
This evaluation assesses how reliably methods maintain object locations as videos are processed online, testing whether their gains persist over longer time horizons.
{We implement this evaluation following the protocol described in~\cite{chalk2026whareformer} to the best of our understanding.} \cref{fig:comparison_pcl} compares PCL at sampled lengths. CoMem consistently maintains higher PCL than Whareformer across all three datasets. These curves show that our gains extend to persistent localization over time.

\noindent\textbf{Qualitative results.}
We show qualitative examples from challenging scenes and long sequences, as well as the evolution of competing hypotheses.

\noindent\textit{Association under clutter and spatial proximity.}
\cref{fig:qualitative_2d} shows cluttered hand--object interactions and objects in close spatial proximity, where occlusion and nearby distractors make association challenging.
CoMem preserves object identities in cases where Whareformer produces incorrect matches, demonstrating robustness to ambiguities.

\noindent\textit{Long-term identity continuity.}
\cref{fig:qualitative_3d} shows a spatula over 45,329 frames containing 3,659 annotated observations.
Both methods correctly associate the first two sampled observations, but Whareformer subsequently links the track to other objects, resulting in an incorrect 3D trajectory.
CoMem maintains the spatula's identity across all five sampled frames and correctly retains it in 98.7\% of observations over the full track, compared with 31.5\% for Whareformer.

\noindent\textit{Evolution of competing hypotheses.}
\cref{fig:vis_mht_inf} shows that CoMem preserves distinct identities for visually similar parts of the same object, tracking the blender cup and base separately as they transition from disassembled parts to an assembled blender.
CoMem maintains competing hypotheses that associate the cup with the base's track, create a new track, or preserve its original identity.
Although the correct hypothesis initially ranks fourth, subsequent observations allow our scorer to promote it to first place and prune the incorrect alternatives.
Therefore, CoMem correctly preserves the base’s identity in 99.7\% of observations, compared with 3.2\% for Whareformer.
This example illustrates how maintaining competing histories helps preserve part identities through changes in object configuration.

\begin{table*}[ht]
\centering
\small
\setlength{\tabcolsep}{6pt}
\renewcommand{\arraystretch}{1.08}

\begin{minipage}[t]{0.28\textwidth}
\vspace{0pt}
\centering
\caption{Analysis of competing histories during association training.}
\begin{tabular}{@{}lcc@{}}
\toprule
Training strategy & mPCL & IDF1 \\
\midrule
SHT online & 65.2 & 88.2 \\
\textbf{MHT online} & \textbf{71.9} & \textbf{90.0} \\
\bottomrule
\end{tabular}

\label{tab:abl_online_training}
\end{minipage}
\hfill
\begin{minipage}[t]{0.40\textwidth}
\vspace{0pt}
\centering
\caption{Analysis of beam width $B$ and exp. rate $C$.}
\vspace{-6px}
\begin{tabular*}{\linewidth}{@{\extracolsep{\fill}}lcccc@{}}
\toprule
$(B,C)$ & $(1,1)$ & $(3,3)$ & $(9,3)$ & $(9,9)$ \\
\midrule
mPCL & 52.4& 68.1& 75.3& 74.3\\
IDF1 & 84.0& 89.3& 91.3 & 91.0\\
\midrule
FPS & 152 & 95& 59 & 28\\
\bottomrule
\end{tabular*}
\vspace{-7px}

\label{tab:abl_beam_expansion}
\end{minipage}
\hfill
\begin{minipage}[t]{0.28\textwidth}
\vspace{0pt}
\centering
\caption{Discrepancy analysis among candidate hypotheses.}
\begin{tabular}{@{}lrrr@{}}
\toprule
Quantity & Min. & Max. & Range \\
\midrule
Tracks & 6.4& 9.9& 3.5\\
Centroids & 436.8& 651.5& 214.7\\
\bottomrule
\end{tabular}

\label{tab:hypothesis_discrepancy}
\end{minipage}

\vspace{-10px}
\end{table*}

\subsection{Ablation Study}

We analyze the contributions of CoMem on IT3DEgo, using Whareformer as the baseline.

\noindent\textbf{Core components.} In \cref{tab:abl_core}, we progressively add the components of CoMem. We first introduce multi-hypothesis tracking only at inference, using the pretrained Whareformer association model without retraining. At each frame, we prune and retain the top $B$ hypotheses by cumulative association scores $s$, and select the highest-scoring hypothesis as the final prediction.
This improves mPCL from 58.1 to 64.1 and IDF1 from 87.9 to 89.3, showing the benefit of retaining
alternative association histories.
Learning associations without the global hypothesis ranking~\cref{eq:global_hypothesis_score} from competing
histories further increases performance to 71.9 mPCL and 90.0 IDF1. 
Finally, evidence-based hypothesis ranking achieves 75.3 mPCL and 91.3 IDF1, improving
+3.4 and +1.3 over likelihood-based pruning.

\noindent\textbf{Hypothesis scoring strategies.} 
As discussed in~\cref{sec:hypothesis_ranking}, precisely predicting hypothesis scores is important to guide hypothesis pruning.
To ablate the effectiveness of our evidence scorer, we compare it with three alternative scorer designs, by keeping the association model, branching procedure and beam width unchanged. \emph{Likelihood-correction} learns a residual correction to cumulative association likelihood; \emph{State-based} scores current object memories using an LSTM~\cite{hochreiter1997lstm} as in~\cite{kim2018eccv}; and
\emph{Pairwise-global} converts pairwise hypothesis comparisons into a global
ranking. The results of our evidence scorer exceeds the strongest
alternative in each metric by 3.3 and 0.5 points, supporting
ranking hypotheses through the historical evidence behind their
assignments. Further implementation details are provided in the
supplementary material.

\noindent\textbf{Comparison levels.}
We isolate the contributions of within- and cross-hypothesis comparisons in \cref{tab:abl_comparisons}. Without either module, the scorer independently evaluates each hypothesis using its retained historical association evidence, achieving 66.7 mPCL. Adding within-hypothesis comparison increases mPCL to 69.4 by considering competing tracks, while cross-hypothesis comparison alone reaches 71.5 by contrasting evidence for the same observations across histories. Combining both yields 75.3 mPCL, demonstrating that the two comparison levels provide complementary information beyond independent hypothesis scoring.

\noindent\textbf{Learning from competing histories.}
To distinguish the benefit of competing memory states from training on predicted histories alone, \cref{tab:abl_online_training} compares online single-hypothesis training (SHT), which follows a single predicted history, with our multi-hypothesis training. Both models use the same MHT inference configuration. Training across competing histories improves mPCL from 65.2 to 71.9 and IDF1 from 88.2 to 90.0. These gains indicate that learning from multiple alternative memory states provides benefits beyond simply exposing the association model to errors along a single predicted history.

\noindent\textbf{Beam width and expansion rate.}
We examine the accuracy-speed trade-off in \cref{tab:abl_beam_expansion}. $(B,C)=(1,1)$ evaluates the MHT-trained associator under greedy single-hypothesis inference.  Increasing $(B,C)$ from $(1,1)$ to $(9,3)$ consistently improves performance while maintaining real-time processing, demonstrating the benefit of retaining more competing histories. However, generating 81 candidate hypotheses with $C=9$ slightly reduces accuracy while lowering throughput to 28 FPS.

\noindent\textbf{Hypothesis discrepancy.}
Alternative assignments change both track identities and memory structure: creating a new track increases track count, whereas assigning to an existing track can create or update an appearance centroid. \cref{tab:hypothesis_discrepancy} quantifies this variation. For each sequence, we record the minimum and maximum track and centroid counts and their respective gaps, then average these statistics across sequences. The average gaps are 3.5 tracks and 214.7 centroids, with centroid counts summed over all tracks within each hypothesis. These differences show that competing association histories produce distinct memory structures.

\section{Conclusion}
\label{sec:conclusion}
We presented CoMem, a persistent egocentric 3D tracking method that maintains competing association histories with independently evolving object memories. Learning across these histories exposes the association model to diverse memory states, while our multi-level evidence-based scorer evaluates hypotheses by comparing alternative assignments within and across memories. Experiments on three benchmarks demonstrate improvements in persistent 3D localization and identity association over prior methods. A limitation is that CoMem branches at every frame, even when associations are unambiguous. Preliminary entropy-based adaptive branching yielded mixed results across datasets, motivating future work on learning when and where to branch to improve efficiency without sacrificing accuracy.

{
    \small
    \bibliographystyle{ieeenat_fullname}
    \bibliography{main}
}

\clearpage
\appendix
\maketitlesupplementary

\setcounter{table}{0}
\renewcommand{\thetable}{A\arabic{table}}
\setcounter{figure}{0}
\renewcommand{\thefigure}{A\arabic{figure}}

\begin{algorithm}[t]
\caption{CoMem: Tracking with Competing Object Memories}
\label{alg:comem}
\small
\algrenewcommand{\algorithmicindent}{0.8em}
\begin{algorithmic}[1]
\Require Observations $\{\mathcal{O}_t\}_{t=1}^{T}$;
association model $f_\theta$; hypothesis scorer;
beam width $B$; expansion rate $C$
\Ensure Selected association history and memories

\Statex \textcolor{gray}{\textit{Hypothesis: history, memory, and score.}}
\State Initialize $\mathcal{H}_0 \gets \{(\varnothing,\varnothing,0)\}$

\For{$t=1,\ldots,T$}
    \State $\mathcal{H}_t^c \gets \varnothing$

    \Statex \hspace{0.8em}%
    \algheading{\textcolor{algblue} {\textbf{Associate and generate assignments}}}
    \For{each $h \in \mathcal{H}_{t-1}$}
        \State $\mathbf{P}_t^h
               \gets f_\theta(\mathcal{O}_t,\mathcal{M}_{t-1}^h)$
        \State $\mathcal{A}_t^h
               \gets \Call{TopAssignments}{\mathbf{P}_t^h,C}$

        \Statex \hspace{1.6em}%
        \algheading{\textcolor{algblue}{\textbf{Branch and update memories}}}
        \For{each $\mathbf{Y}_t \in \mathcal{A}_t^h$}
            \State $h' \gets \Call{Copy}{h}$

            \Statex \hspace{2.4em}%
            \textcolor{gray}{\textit{Collect pre-update evidence}}
            \State $\mathcal{E}_t
                   \gets \Call{Evidence}
                   {\mathcal{O}_t,\mathbf{Y}_t,
                    \mathcal{M}_{t-1}^h,\mathbf{P}_t^h}$

            \Statex \hspace{2.0em}
                \textcolor{gray}{\textit{Update memory and attach evidence}}
            \Statex \hspace{2.4em}%
                \textcolor{gray}{\textit{to updated/new centroids (\cref{eq:hypothesis_update,eq:augmented_appearance_memory})}}
            \State $\mathcal{M}_t^{h'}
                   \gets \mathcal{U}(
                   \mathcal{M}_{t-1}^{h'},
                   \mathcal{O}_t,\mathbf{Y}_t)$

            \State $\mathbf{Y}_{1:t}^{h'}
                   \gets (\mathbf{Y}_{1:t-1}^{h},\mathbf{Y}_t)$
            \Statex \hspace{2.4em}%
                    \textcolor{gray}{\textit{Accumulate log-likelihood (\cref{eq:hypothesis_update})}}
            \State $s_t^{h'}
                   \gets s_{t-1}^{h}
                   + \sum_{n=1}^{N_t}
                   \log[\mathbf{p}_t^{n,h}]_{y_t^n}$
            \State $\mathcal{H}_t^c
                   \gets \mathcal{H}_t^c \cup \{h'\}$
        \EndFor
    \EndFor

    \Statex \hspace{0.8em}%
    \algheading{\textcolor{algblue}{\textbf{Score hypotheses and prune}}}
    \Statex \hspace{0.8em}%
            \textcolor{gray}{\textit{See Algorithm~\ref{alg:scorer}}}
    \State $\{r_t^h\}
           \gets \Call{ScoreHypotheses}{\mathcal{H}_t^c}$

    \State $\mathcal{H}_t
           \gets \Call{TopB}{\mathcal{H}_t^c,\{r_t^h\},B}$
\EndFor

\State $h^\star \gets \arg\max_{h\in\mathcal{H}_T} r_T^h$
\State \Return
       $(\mathbf{Y}_{1:T}^{h^\star},\mathcal{M}_T^{h^\star})$
\end{algorithmic}
\end{algorithm}

\begin{algorithm}[t]
\caption{Multi-level Evidence Comparison for Hypothesis Scoring}
\label{alg:scorer}
\small
\algrenewcommand{\algorithmicindent}{0.8em}
\begin{algorithmic}[1]
\Require Candidate hypotheses $\mathcal{H}_t^c$;
trained evidence encoding, comparison, pooling,
and scoring networks
\Ensure Hypothesis scores $\{r_t^h\}_{h\in\mathcal{H}_t^c}$

\Function{ScoreHypotheses}{$\mathcal{H}_t^c$}

    \Statex \hspace{0.8em}%
    \algheading{\textcolor{algblue}{Encode and compare within hypotheses}}
    \For{each $h \in \mathcal{H}_t^c$}
        \Statex \hspace{1.6em}%
                \textcolor{gray}{\textit{Read records at retained appearance centroids}}
        \State $\mathcal{E}^h
               \gets \Call{ReadEvidence}{\mathcal{M}_t^h}$
        \For{each $e \in \mathcal{E}^h$}
            \State $(v_e^k,\{v_e^u\})
                   \gets \Call{EncodeLocal}{e}$
            \Statex \hspace{2.4em}%
                    \textcolor{gray}{\textit{Compare tracks (Eq.~\eqref{eq:within_hypothesis_comparison})}}
            \State $\tilde{v}_e^k
                   \gets \Call{CompareWithin}
                   {v_e^k,\{v_e^u\}}$
        \EndFor
    \EndFor

    \Statex \hspace{0.8em}%
    \algheading{\textcolor{algblue}{Compare across hypotheses}}
    \For{each $h \in \mathcal{H}_t^c$}
        \For{each $e \in \mathcal{E}^h$}
            \Statex \hspace{2.4em}%
                    \textcolor{gray}{\textit{Same observation in other hypotheses}}
            \State $\mathcal{D}_e
                   \gets \Call{MatchRecords}
                   {e,h,\mathcal{H}_t^c}$
            \Statex \hspace{2.4em}%
                    \textcolor{gray}{\textit{Exclude identical records and duplicates}}
            \State $\mathcal{D}_e
                   \gets \Call{DistinctRecords}{\mathcal{D}_e,e}$
            \State $\mathcal{V}_e
                   \gets \{\tilde{v}_{e'}^{k'}:
                            e'\in\mathcal{D}_e\}$
           \Statex \hspace{2.4em}%
                    \textcolor{gray}{\textit{Compare hypotheses (Eq.~\eqref{eq:cross_hypothesis_comparison})}}
            \State $\hat{v}_e^k
                   \gets \Call{CompareAcross}
                   {\tilde{v}_e^k,\mathcal{V}_e}$
        \EndFor
    \EndFor

    \Statex \hspace{0.8em}%
    \algheading{\textcolor{algblue}{Pool evidence and score} } 
    \State $\bar{s}_t
           \gets \dfrac{1}{|\mathcal{H}_t^c|}
           \sum_{h\in\mathcal{H}_t^c}s_t^h$
    \For{each $h \in \mathcal{H}_t^c$}
        \State $z_t^h
               \gets \operatorname{AttnPool}_{q}
               (\{\hat{v}_e^k\}_{e\in\mathcal{E}^h})$
        \State $r_t^h
               \gets \Phi_{\mathrm{sc}}
               ([z_t^h;\,s_t^h-\bar{s}_t])$
    \EndFor

    \State \Return $\{r_t^h\}_{h\in\mathcal{H}_t^c}$
\EndFunction
\end{algorithmic}
\end{algorithm}

\section{Additional Method Details}

\subsection{Algorithm Overview}

\noindent\textbf{Tracking workflow.} Algorithm~\ref{alg:comem} summarizes CoMem's pipeline. At each timestep $t$, the shared association model $f_\theta$ predicts association probabilities $\mathbf{P}_t^h$ for observations $\mathcal{O}_t$, conditioned on the memory $\mathcal{M}_{t-1}^h$ of each retained hypothesis $h\in\mathcal{H}_{t-1}$. The top $C$ feasible joint assignments $\mathcal{A}_t^h$ generate child hypotheses with independently updated memories and cumulative association scores.
Specifically, each assignment $\mathbf{Y}_t\in\mathcal{A}_t^h$ creates a child hypothesis $h'$ with an extended association history $\mathbf{Y}_{1:t}^{h'}$, independently updated memory $\mathcal{M}_t^{h'}$, and cumulative association score $s_t^{h'}$.
Before updating the memory, we collect association evidence $\mathcal{E}_t$, which is then stored with observation locations at the updated or newly created appearance centroids. The resulting candidate set $\mathcal{H}_t^c$ contains at most $BC$ hypotheses. The hypothesis scorer assigns each candidate a score $r_t^h$, and the top $B$ candidates form the retained set $\mathcal{H}_t$. At the final frame, the highest-scoring hypothesis $h^\star$ provides the output association history and object memories.

\noindent\textbf{Scoring workflow.}
Algorithm~\ref{alg:scorer} details the scoring of candidate hypotheses $\mathcal{H}_t^c$. For each hypothesis $h$, we retrieve the historical evidence records $\mathcal{E}^h$ stored at its retained appearance centroids. Each record $e\in\mathcal{E}^h$ is encoded into an assigned-track token $\mathbf{v}_e^k$ and competing-track tokens $\{\mathbf{v}_e^u\}$. Within-hypothesis comparison combines these tokens into $\widetilde{\mathbf{v}}_e^k$, representing the relative support for the assigned track. We then retrieve the set $\mathcal{D}_e$ of distinct alternative records for the same observation in other candidate hypotheses, excluding records identical to $e$ and deduplicating the remainder. Comparing $\widetilde{\mathbf{v}}_e^k$ with the corresponding tokens $\mathcal{V}_e$ produces the cross-hypothesis token $\widehat{\mathbf{v}}_e^k$. Attention pooling aggregates these tokens into a hypothesis representation $\mathbf{z}_t^h$. Finally, the scoring network $\Phi_{\mathrm{sc}}$ combines $\mathbf{z}_t^h$ with the centered cumulative association score $s_t^h-\bar{s}_t$ to predict $r_t^h$, where $\bar{s}_t$ is the mean cumulative association score over $\mathcal{H}_t^c$.

\subsection{Evidence Construction and Comparison}

We provide the detailed description of evidence construction and comparison in \cref{sec:hypothesis_ranking}.

\noindent\textbf{Historical Evidence Construction.}
Each evidence record $e$ stores the assigned observation's appearance and 3D location, its frame and detection indices, and reference appearance--location pairs retrieved before the memory update. Specifically, we retrieve (i) up to four centroids from the assigned track $k$, prioritizing the centroid being updated and selecting the remaining ones by appearance similarity; and (ii) up to four appearance-nearest centroids from each of the two competing tracks with the highest predicted association probabilities within hypothesis $h$. 
These settings retain informative association evidence while
keeping the computational cost manageable.
Each subsequent centroid update replaces its stored location and evidence record. Since centroids are updated at different times, the memory retains evidence from multiple past association decisions.

\noindent\textbf{Local Evidence Encoding.}
For each stored evidence record $e$, we compute the compatibility between the assigned observation and each reference centroid using three distance measures: cosine appearance distance, Euclidean appearance distance, and normalized 3D distance. A shared MLP $\Phi_{\mathrm{loc}}$ embeds these distances into reference features. We then average the features separately for each track, producing an assigned-track evidence token $\mathbf{v}_e^k$ and competing-track evidence tokens $\{\mathbf{v}_e^u\}$, where $k$ denotes the assigned track and $u$ indexes the competing tracks recorded in $e$.

\noindent\textbf{Within-hypothesis Comparison.}
For each evidence record $e$, we compare the assigned-track token $\mathbf v_e^k$ with each competing-track token $\mathbf v_e^u$ using a shared MLP. The resulting pairwise features are aggregated and fused with the assigned-track token:
\begin{equation}
\begin{aligned}
\mathbf m_e^{k,u}
&= \Phi_{\mathrm{tr}}\!\left(
[\mathbf v_e^k;\mathbf v_e^u;
 \mathbf v_e^k-\mathbf v_e^u;
 \mathbf v_e^k\odot\mathbf v_e^u]
\right),\\
\widetilde{\mathbf v}_e^k
&= \Psi_{\mathrm{tr}}\!\left(
[\mathbf v_e^k;
 \operatorname{MeanMax}_{u}\mathbf m_e^{k,u}]
\right),
\end{aligned}
\label{eq:within_hypothesis_comparison}
\end{equation}
where $u$ indexes the competing tracks recorded in $e$,
$\Phi_{\mathrm{tr}}$ and $\Psi_{\mathrm{tr}}$ are the comparison
and fusion MLPs, respectively, and $\odot$ denotes element-wise
multiplication. $\operatorname{MeanMax}$ concatenates the mean
and element-wise maximum of the pairwise features across
competing tracks. The resulting token
$\widetilde{\mathbf v}_e^k$ captures the relative support
for the selected association against plausible alternatives.

\noindent\textbf{Cross-hypothesis Comparison.}
For each evidence record $e$, we retrieve records corresponding to the same observation in other candidate hypotheses, identified by their frame and detection indices. Since hypotheses may share earlier association histories, we exclude records identical to $e$ and deduplicate the remaining alternatives so that each distinct interpretation contributes only once. We then compare the within-hypothesis evidence tokens and aggregate their pairwise features:
\begin{equation}
\begin{aligned}
\mathbf c_{e,e'}
&= \Phi_{\mathrm{cr}}\!\left(
[\widetilde{\mathbf v}_e^k;
 \widetilde{\mathbf v}_{e'}^{k'};
 \widetilde{\mathbf v}_e^k-\widetilde{\mathbf v}_{e'}^{k'};
 \widetilde{\mathbf v}_e^k\odot
 \widetilde{\mathbf v}_{e'}^{k'}]
\right),\\
\widehat{\mathbf v}_e^k
&= \Psi_{\mathrm{cr}}\!\left(
[\widetilde{\mathbf v}_e^k;
 \operatorname{MeanMax}_{e'}\mathbf c_{e,e'}]
\right),
\end{aligned}
\label{eq:cross_hypothesis_comparison}
\end{equation}
where $e'$ indexes the retained alternative records and $k'$ denotes the track assigned to the same observation under an alternative hypothesis. $\Phi_{\mathrm{cr}}$ and $\Psi_{\mathrm{cr}}$ are the comparison and fusion MLPs, respectively. As in within-hypothesis comparison, $\operatorname{MeanMax}$ concatenates the mean and element-wise maximum of the pairwise features. Matching records by observation rather than track identity allows comparisons even when hypotheses differ in their track assignments or memory states.

\section{Additional Implementation Details}

We train CoMem using RTX 6000 Ada GPUs, with a base learning rate of $\text{10}^{-4}$, using learning rate warm-up for 5 epochs followed by cosine decay. We use AdamW with a batch size of 256 and a dropout rate of 0.1. At each training step, we compute mPCL and IDF1 over the frames observed so far within the 64-frame training sequence, using the standard metric definitions. During inference, hypotheses are updated sequentially using only observations available at each time step. For evaluation, we select the highest-ranked hypothesis at the final frame and evaluate its complete association history. Following Whareformer, we report tracking throughput in frames per second (FPS) excluding preprocessing. When a within- or cross-hypothesis comparison set is empty, we bypass the corresponding comparison module and retain its input token. For newly initialized tracks, we set the assigned-track evidence token to zero and construct local evidence solely from competing tracks, since the assigned track has no prior reference centroids.

\begin{table}[t]
\centering
\caption{Architecture of the hypothesis scorer.
All evidence tokens have dimension 128.
The association model follows Whareformer.}
\label{tab:scorer_architecture}
\small
\setlength{\tabcolsep}{4pt}
\renewcommand{\arraystretch}{1.15}
\begin{tabularx}{\columnwidth}{
    @{}l>{\raggedright\arraybackslash}X@{}
}
\toprule
Component & Architecture \\
\midrule
Evidence encoder
& MLP: $3 \rightarrow 128 \rightarrow 128$ \\
$\Phi_{\mathrm{loc}}$
& Input: appearance and spatial distances \\
\midrule
Comparison networks
& MLP: $512 \rightarrow 128 \rightarrow 128$ \\
$\Phi_{\mathrm{tr}},\,\Phi_{\mathrm{cr}}$
& GELU and dropout \\
\midrule
Fusion networks
& Linear: $384 \rightarrow 128$ \\
$\Psi_{\mathrm{tr}},\,\Psi_{\mathrm{cr}}$
& GELU, LayerNorm, and dropout \\
\midrule
Attention pooling
& Shared learnable query: 128 dimensions \\
& Feed-forward: $128 \rightarrow 256 \rightarrow 128$ \\
& Residual connections and LayerNorm \\
\midrule
Scoring head
& MLP: $129 \rightarrow 128 \rightarrow 1$ \\
$\Phi_{\mathrm{sc}}$
& Input: pooled representation and centered cumulative association score \\
\bottomrule
\end{tabularx}
\end{table}

\noindent\textbf{Model architecture.}
Our association model uses Whareformer.
\cref{tab:scorer_architecture} summarizes the hypothesis scorer architecture, which uses 128-dimensional evidence tokens.

\noindent\textbf{Hypothesis scorer variants.}
In \cref{tab:abl_management}, we compare our evidence scorer
with three alternative scoring strategies while keeping the
association model, hypothesis branching procedure, and beam
width fixed.
The variants differ in the information used to evaluate
hypotheses and how this information is converted into a
ranking.

\noindent\emph{Likelihood-correction} learns a residual adjustment to
the cumulative association likelihood scores.
The final score combines the original cumulative likelihood score with a learned correction. The scorer is trained using the same ranking loss as in \cref{eq:memory_ranking_loss}, allowing the scorer to adjust rankings based on accumulated association probabilities.

\noindent\emph{State-based} scorer uses an LSTM to summarize
each hypothesis's association history. At each frame, it
updates a per-hypothesis recurrent state using pooled
association features and confidence statistics, and predicts
a scalar score from the hidden state. Historical assignments
are represented implicitly, without explicitly retaining
and comparing the evidence available when they were made.

\noindent\emph{Pairwise-global} scorer compares pairs of candidate hypotheses
and converts their pairwise predictions into a global ranking
for hypothesis selection.
This provides an alternative to directly predicting a scalar
score for each hypothesis.

\noindent\textbf{Compared methods.}
We discuss more details about comparable methods evaluated in \cref{sec:experiments}.

\noindent\emph{Random Matching} uniformly assigns observations to
existing tracks or a new track.

\noindent\emph{Out of Sight, Lost (OSL)} terminates tracks when
objects leave view, creating new identities upon reappearance.

\noindent\emph{Out of Sight, Out of Mind (OSOM)} is an oracle
with perfect identity associations. However, tracks are frozen
outside the field of view, 
thereby providing no out-of-view localization.

\noindent\emph{ByteTrack} associates objects in 2D. Its outputs
are subsequently lifted to 3D for evaluation.

\noindent\emph{IT3DEgo} uses initial-frame templates to initialize the tracks, with lifted observations. Its enrollment procedure assumes a known object count, providing additional information unavailable to CoMem.

\noindent\emph{LMK} uses Hungarian matching with appearance and
3D location costs, retaining tracks during observation gaps.

\noindent\emph{LMK-Inf} extends LMK to retain every past assignment,
using nearest-neighbour appearance and location distances
over the full history.

\noindent\emph{Whareformer} learns associations from appearance
and spatial distances using a transformer with a learnable
new-track token.

\section{Additional Ablation Study}

We conduct additional ablation studies on IT3DEgo.

\begin{table}[]
    \centering
    \caption{Training Sequence Length Variation.}
    \begin{tabular}{@{}ccc@{}}
    \toprule
    Sequence length & mPCL & IDF1 \\
    \midrule
    8   & 58.5 & 88.9 \\
    16  & 66.2 & 89.3 \\
    32  & 69.8 & 89.9 \\
    \textbf{64}  & \textbf{71.9} & \textbf{90.0} \\
    128 & 70.5 & 89.7 \\
    \bottomrule
    \end{tabular}

    \label{tab:supp_training_seq}
\end{table}

\begin{table}[t]
    \centering
    \caption{Ablation of the maximum number of reference
    centroids retrieved per track for evidence construction.}
    \begin{tabular}{@{}lcc@{}}
        \toprule
        Reference centroids & mPCL & IDF1 \\
        \midrule
        1   & 73.9 & 90.5 \\
        2   & 73.8 & 90.8 \\
        4 (default) & 75.3 & 91.3 \\
        8   & 75.4 & 91.1 \\
        16 & 72.8 & 90.8 \\
        \bottomrule
    \end{tabular}

    \label{tab:abl_reference_centroids}
\end{table}

\noindent\textbf{Training sequence variation.} We vary the online training sequence length from 8 to
128 frames and evaluate using likelihood-based MHT without the learned hypothesis scorer.
As shown in \cref{tab:supp_training_seq}, increasing the length from 8 to 64 frames improves mPCL from 58.5 to 71.9 and IDF1 from 88.9 to 90.0. This suggests that longer training-time predicted histories help the association model handle evolving memory states. Extending training sequences to 128 frames provides no further improvement, with mPCL and IDF1 decreasing to 70.5 and 89.7, respectively. These results validate our default choice of 64 frames.

\noindent\textbf{Joint Training.} 
We compare our two-stage procedure with jointly updating the association model and hypothesis scorer using their respective training objectives. Joint training reduces mPCL and IDF1 by 4.7 and 2.1, respectively. We observe that continued improvements in pairwise ranking do not translate into better selection of the highest-quality hypotheses. Improving comparisons among lower-ranked candidates can benefit the pairwise objective without correcting errors near the pruning boundary, which directly affect subsequent tracking.
One possible explanation is that the scorer reaches its best hypothesis-selection performance earlier than the association model reaches its best association performance. Our two-stage procedure allows the training durations of the two components to be controlled separately.

\noindent\textbf{Reference centroids.} We vary the maximum number of reference centroids retrieved from each assigned or competing track while keeping all other settings fixed. \cref{tab:abl_reference_centroids} examines how the amount of reference evidence affects hypothesis ranking and
the final tracking. Increasing from one to four improves mPCL from 73.9 to 75.3, suggesting that multiple reference centroids provide more information regarding association evidence. Further increases yield similar or lower performance. These show that including additional centroids does not necessarily improve hypothesis ranking and our default choice strikes a balance between tracking accuracy and computational cost.

\begin{table}[t]
    \centering
    \small
    \caption{Effect of the maximum number of competing
    tracks per evidence record.}
    \label{tab:supp_competing_tracks}
    \begin{tabular}{@{}lcc@{}}
        \toprule
        Competing tracks & mPCL & IDF1 \\
        \midrule
        0 & 71.5& 91.1\\
        1 & 74.2 & 91.1 \\
        2 (default) & 75.3 & 91.3 \\
        4 & 74.8 & 91.3 \\
        8 & 74.7 & 91.6 \\
        \bottomrule
    \end{tabular}
\end{table}

\noindent\textbf{Competing Tracks.} We vary the maximum number of competing tracks included in each historical evidence record.
Competing tracks are selected by their predicted association probabilities, excluding the assigned track.
As shown in \cref{tab:supp_competing_tracks}, increasing the number from 0 to 2 improves both mPCL and IDF1, demonstrating that comparison with plausible alternatives provides useful evidence for hypothesis ranking. Adding more competing tracks doesn't show further stable improvements. Therefore, we choose 2 as default considering both accuracy and efficiency.

\noindent\textbf{Scorer inputs.}
We examine the contribution of the centered cumulative association score to hypothesis ranking. The evidence-only variant predicts scores directly from the pooled evidence representation $\mathbf{z}_t^h$, whereas the full scorer uses $[\mathbf{z}_t^h;\,s_t^h-\bar{s}_t]$. Both variants are trained using the same ranking objective. Removing the likelihood input reduces mPCL and IDF1 by 2.6 and 0.4 points, respectively, suggesting that accumulated association confidence complements the retained historical evidence. Specifically, evidence records are replaced upon subsequent centroid updates, whereas cumulative likelihood aggregates association probabilities over the full tracking history. The combined input therefore provides both explicit association evidence and a summary of accumulated confidence.


\section{Additional Qualitative Examples}

\begin{figure*}
    \centering
    \includegraphics[width=\linewidth]{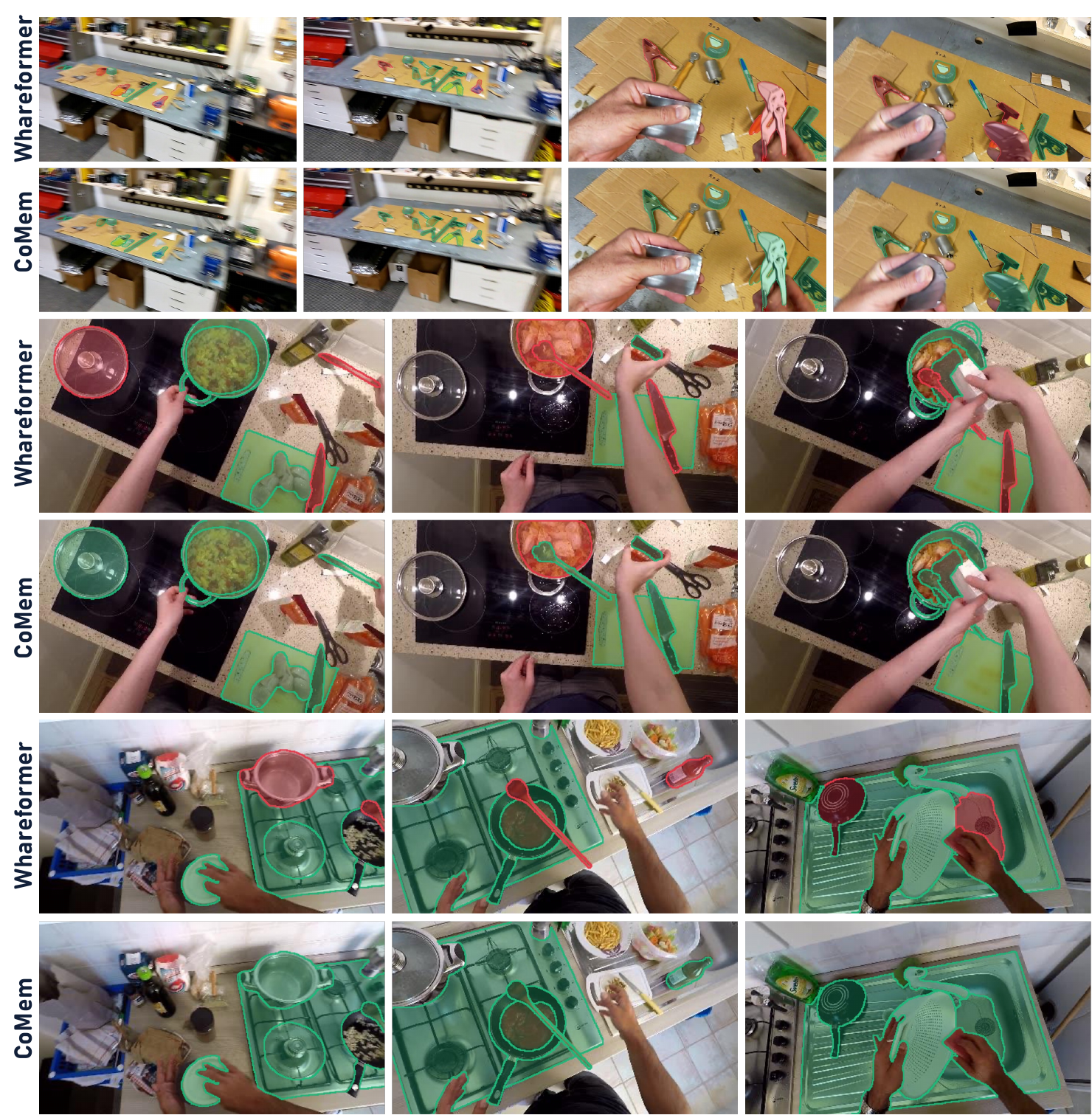}
    \caption{\textbf{Additional qualitative comparisons.} We show the cases with clutter and human-object interactions. Each pair of rows compares Whareformer (top) with CoMem (bottom) across sampled frames from the same sequence. Green and red masks indicate correct and incorrect associations, respectively.}
    \label{fig:supp_qual2d_1}
\end{figure*}

\begin{figure*}
    \centering
    \includegraphics[width=\linewidth]{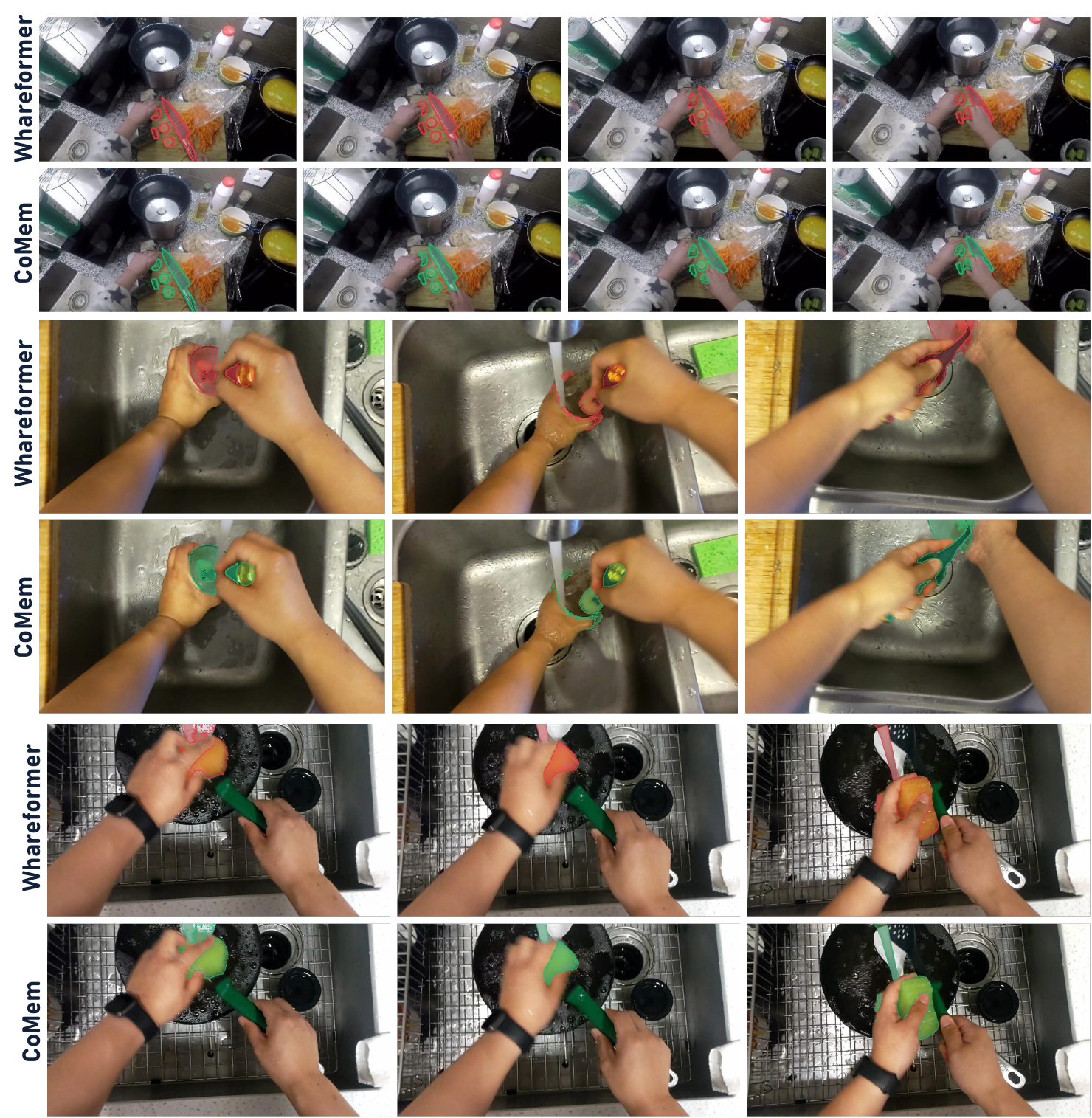}
    \caption{\textbf{Additional qualitative comparisons.} We show examples involving spatial proximity, occlusion, and changes in object state (e.g., dicing a cucumber). Each pair of rows compares Whareformer (top) with CoMem (bottom) across sampled frames from the same sequence. Green and red masks indicate correct and incorrect associations, respectively.}
    \label{fig:supp_qual2d_2}
\end{figure*}

\begin{figure*}
    \centering
    \includegraphics[width=\linewidth]{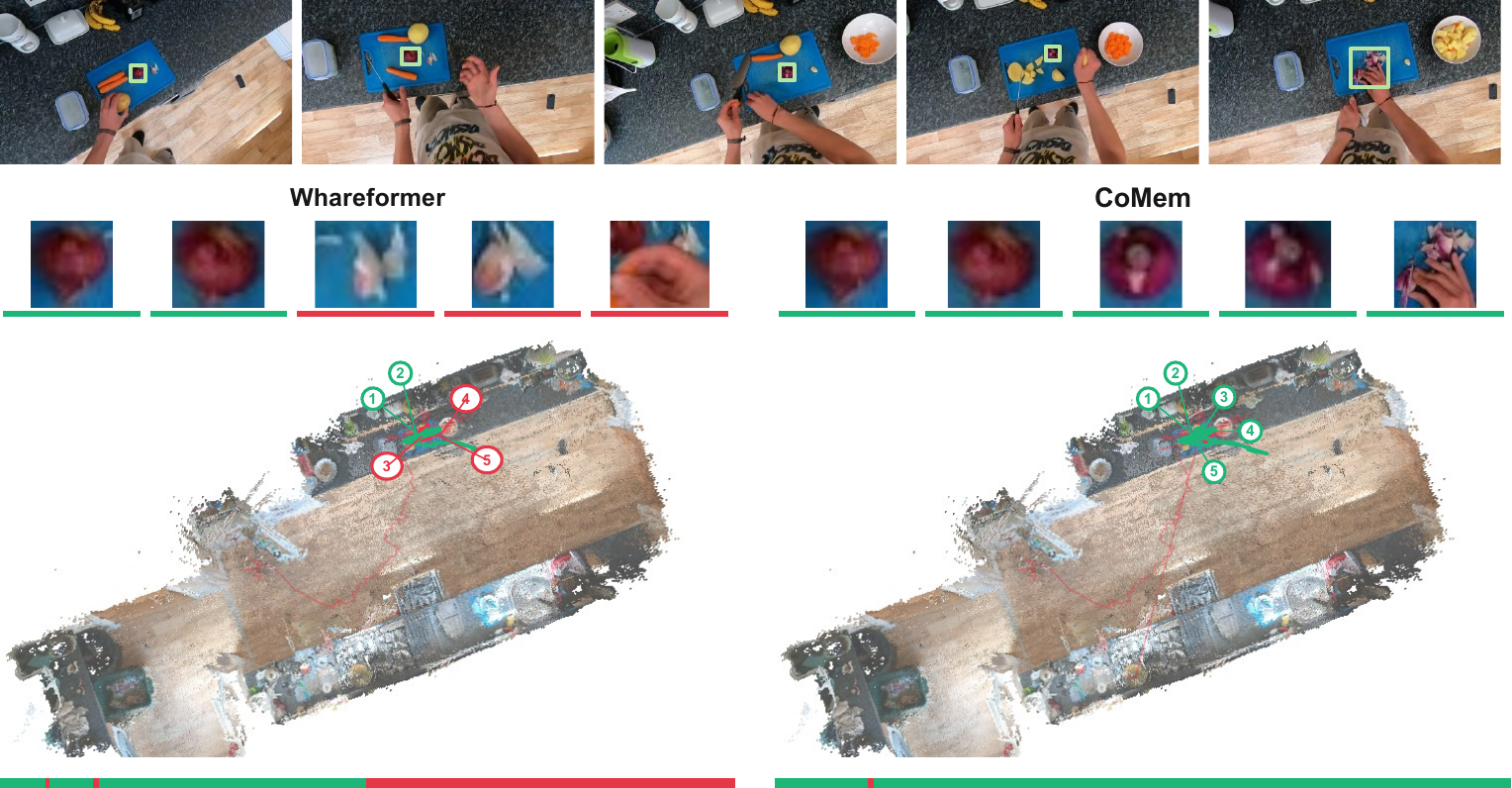}
    \caption{\textbf{Tracking through changes in object appearance and state.} An onion is tracked during food preparation, including chopping. Top: Five sampled frames with the target object highlighted. Middle: Crops of the objects associated with the target track by Whareformer (left) and CoMem (right). Bottom: Predicted 3D trajectories. Green and red bars indicate correct and incorrect associations. The bottom bars summarize association correctness over the sequence.}
    \label{fig:supp_qual3d_1}
\end{figure*}

\begin{figure*}
    \centering
    \includegraphics[width=\linewidth]{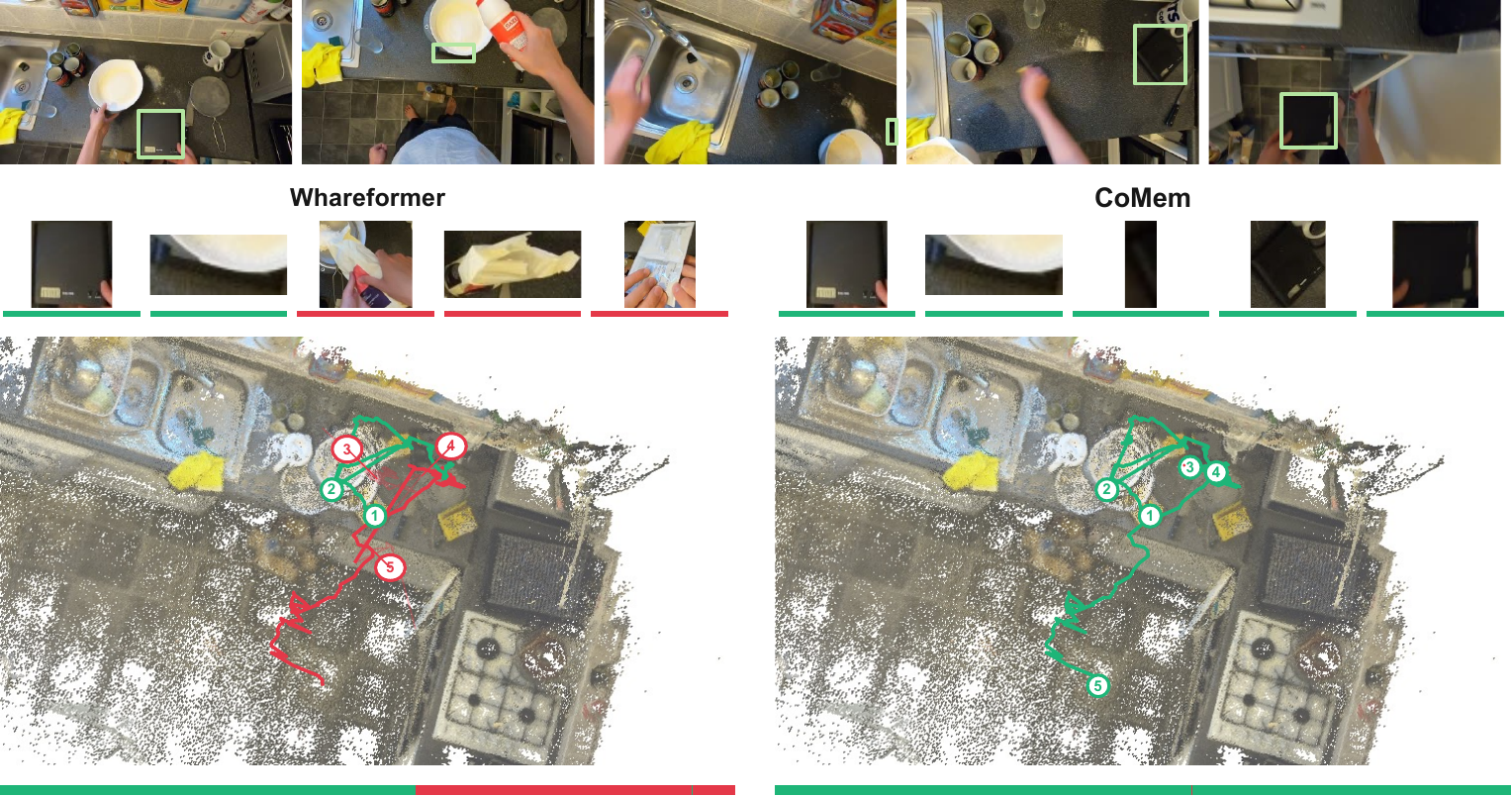}
    \caption{\textbf{Tracking under occlusion and relocation.} A kitchen scale is tracked as it is used, partially occluded, and moved within the scene. Top: Five sampled frames. Middle: Associated object crops from Whareformer (left) and CoMem (right). Bottom: Predicted 3D trajectories. Green and red indicate correct and incorrect associations, respectively.}
    \label{fig:supp_qual3d_2}
\end{figure*}

\begin{figure*}
    \centering
    \includegraphics[width=\linewidth]{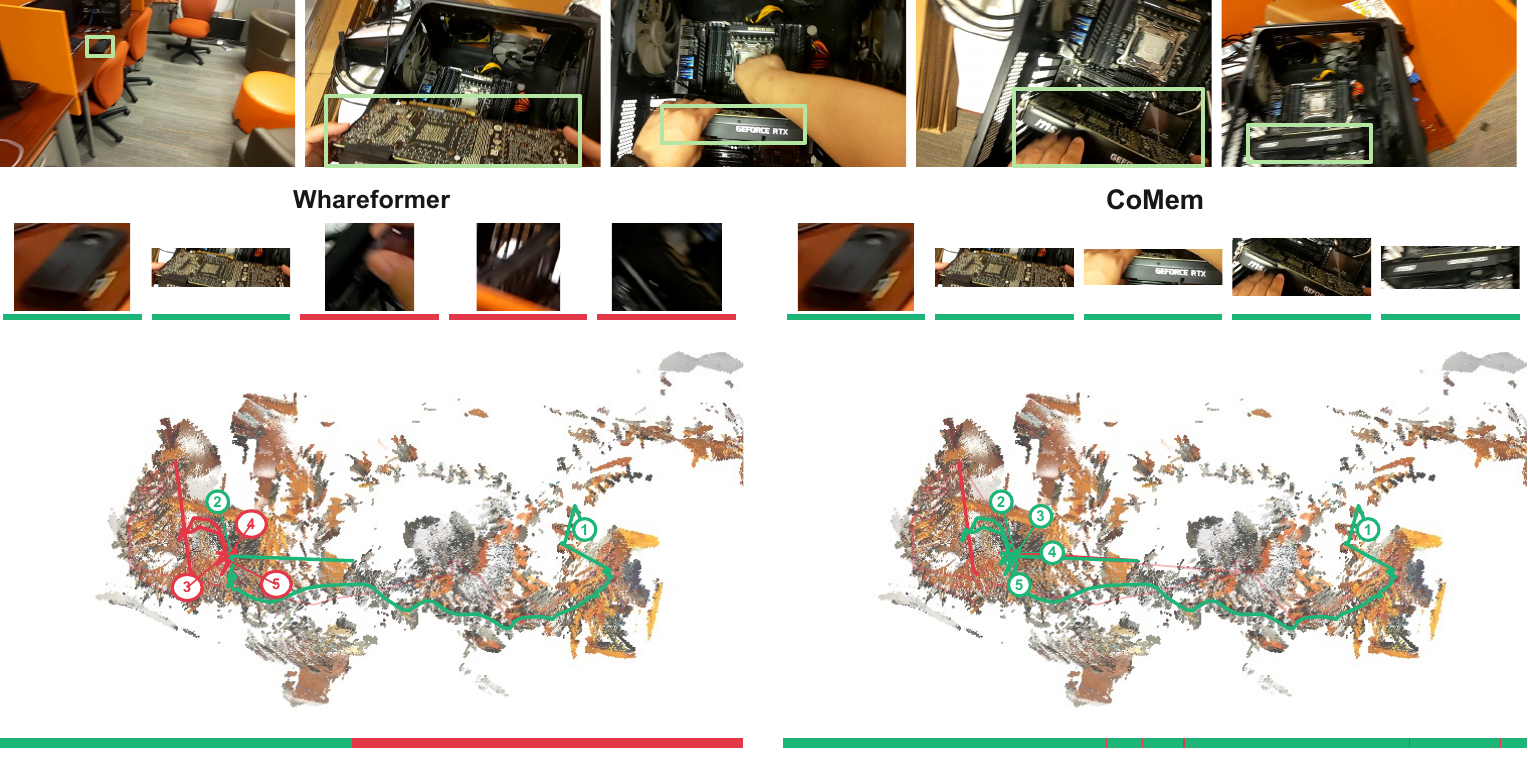}
    \caption{\textbf{Tracking during assembly.} A graphics card undergoes changes in viewpoint and partial occlusion as it is handled and positioned inside a computer. Top: Five sampled frames. Middle: Associated object crops from Whareformer (left) and CoMem (right). Bottom: Predicted 3D trajectories. Green and red indicate correct and incorrect associations,
respectively.}
    \label{fig:supp_qual3d_3}
\end{figure*}

\begin{figure*}
    \centering
    \includegraphics[width=\linewidth]{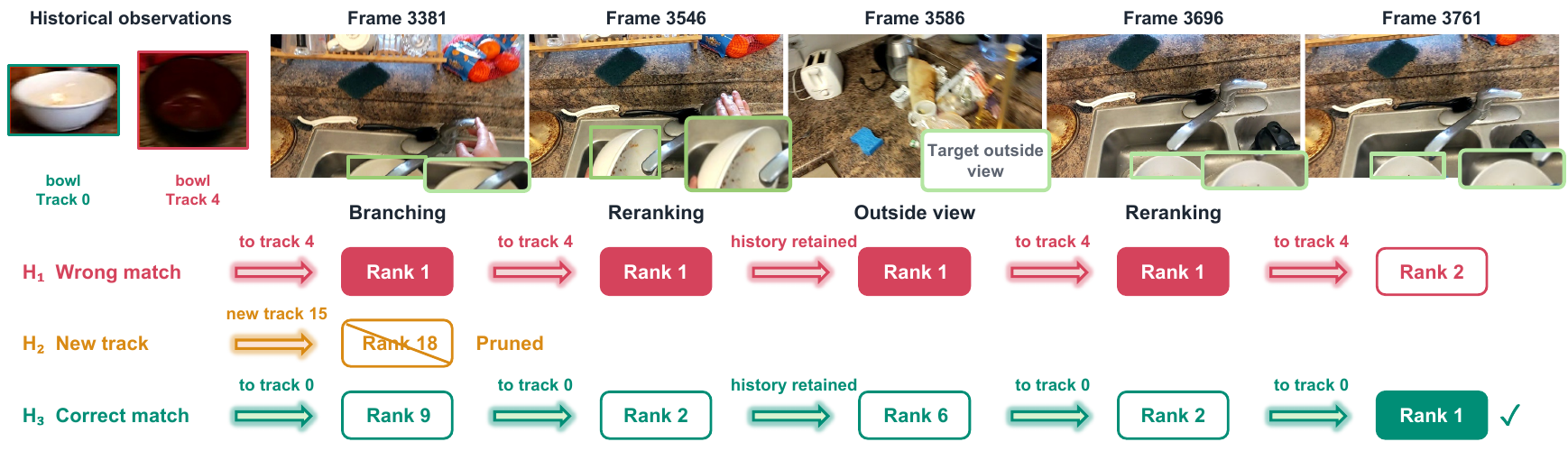}
    \caption{\textbf{Maintaining competing hypotheses through an out-of-view interval.} CoMem considers matching the target bowl to another bowl (track~4), creating a new track, or preserving its identity (track~0). The correct hypothesis initially ranks ninth and remains in the beam despite rank fluctuations, including during the target's absence from view. It eventually reaches first place, overtaking the incorrect match.}
    \label{fig:supp_mht_1}
\end{figure*}

\begin{figure*}
    \centering
    \includegraphics[width=\linewidth]{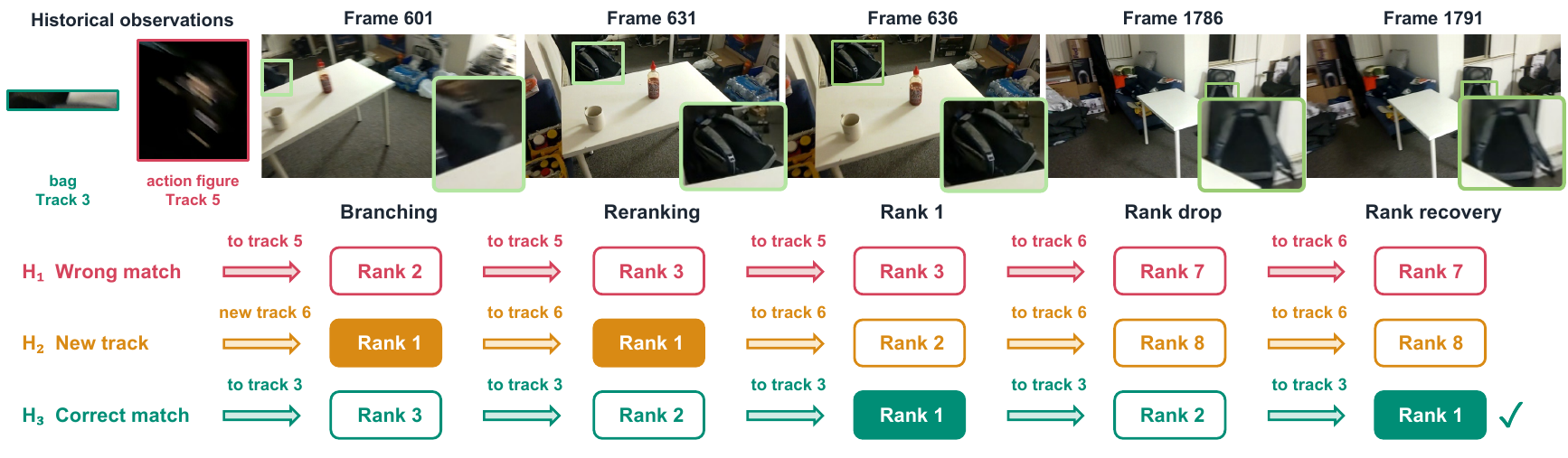}
    \caption{\textbf{Hypothesis reranking and recovery over time.} For the target bag, CoMem initially considers an incorrect match to an action figure, a new track, and the correct association. Although creating a new track initially ranks first, the identity-preserving hypothesis rises from third to first. It later drops to second at frame~1786 before returning to first at frame~1791, illustrating how retaining competing histories allows recovery from temporary ranking errors.}
    \label{fig:supp_mht_2}
\end{figure*}

\begin{figure*}
    \centering
    \includegraphics[width=\linewidth]{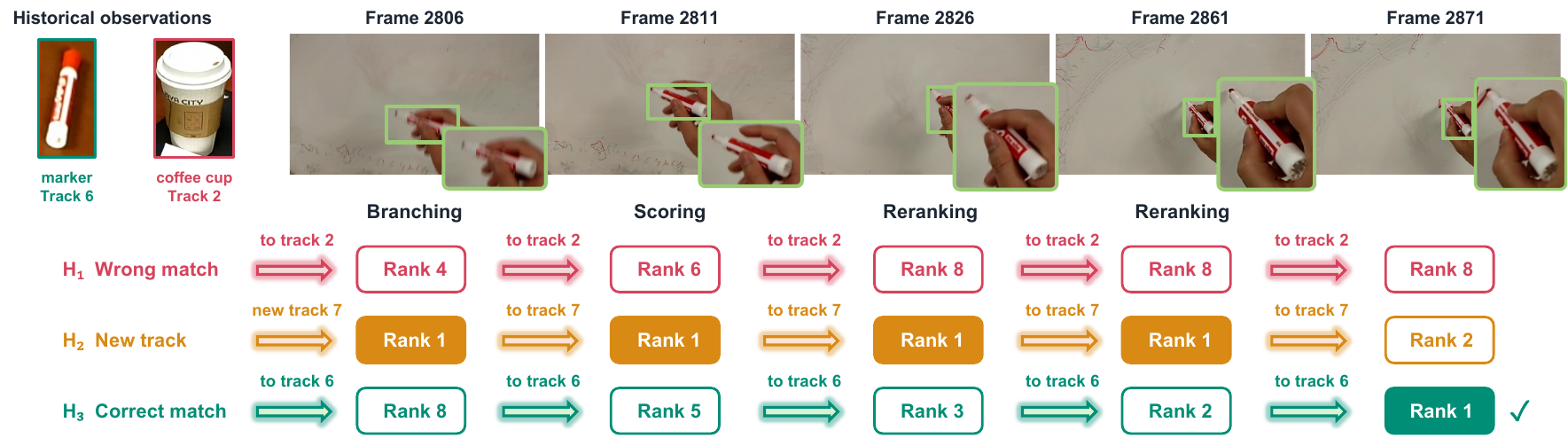}
    \caption{\textbf{Progressive promotion of an initially low-ranked hypothesis.} For the target marker, CoMem considers an incorrect match to a coffee cup, creating a new track, and preserving the existing identity. The correct hypothesis initially ranks eighth but is retained and progressively promoted to first as further observations arrive.}
    \label{fig:supp_mht_3}
\end{figure*}

We provide additional qualitative examples in \cref{fig:supp_qual2d_1,fig:supp_qual2d_2,fig:supp_qual3d_1,fig:supp_qual3d_2,fig:supp_qual3d_3,fig:supp_mht_1,fig:supp_mht_2,fig:supp_mht_3}.

\clearpage

\end{document}